\documentclass{article}
\ifdefined\pdfminorversion\pdfminorversion=7\relax\fi
\usepackage{iclr2027_conference,times}
\usepackage[T1]{fontenc}
\usepackage[utf8]{inputenc}
\usepackage{amsmath,amssymb}
\usepackage{graphicx,booktabs,array,tabularx,multirow}
\usepackage{float,placeins,wrapfig}
\usepackage{xcolor,colortbl}
\usepackage{hyperref}
\usepackage{url}

\AddToHook{env/table/begin}{\setlength{\belowcaptionskip}{4pt}}
\AddToHook{env/table*/begin}{\setlength{\belowcaptionskip}{4pt}}

\AddToHook{cmd/@makecol/before}{%
  \ifnum\value{page}=2\relax
    \setlength{\textfloatsep}{12pt}%
    \setlength{\dbltextfloatsep}{12pt}%
    \raggedbottom
  \fi
}

\iclrfinalcopy

\title{When Weak Attention Goes Silent:\\
Repairing Context-Amplified Attention\\
Distortion in Spiking Language Models}

\author{%
Sihang Guo\textsuperscript{\normalfont 1},
Chenlin Zhou\textsuperscript{\normalfont 1,3},
Jiaqi Wang\textsuperscript{\normalfont 2,3},
Qingyan Meng\textsuperscript{\normalfont 3}\thanks{Corresponding authors.}\hspace{0.45em},
Zhengyu Ma\textsuperscript{\normalfont 1,3}\footnotemark[\value{footnote}]\\
\textsuperscript{1}Peking University, Shenzhen, China\\
\textsuperscript{2}Harbin Institute of Technology (Shenzhen), Shenzhen, China\\
\textsuperscript{3}Peng Cheng Laboratory, Shenzhen, China\\
\texttt{mengqy@pcl.ac.cn, mzhygood@gmail.com}%
}

\hypersetup{
  hidelinks,
  pdftitle={When Weak Attention Goes Silent: Repairing Context-Amplified Attention Distortion in Spiking Language Models},
  pdfauthor={Sihang Guo, Chenlin Zhou, Jiaqi Wang, Qingyan Meng, Zhengyu Ma}
}

\definecolor{DCPNshade}{gray}{0.95}
\newcolumntype{H}{>{\columncolor{DCPNshade}}c}

\newcolumntype{G}[1]{@{\hspace{#1}}>{\columncolor{white}[\dimexpr#1-\tabcolsep+0.2pt\relax][\tabcolsep]}c}

\begin{document}

\maketitle

\begin{abstract}
Spiking neural networks (SNNs) offer sparse, event-driven inference for large language models (LLMs). 
Converting pretrained artificial neural networks (ANNs) to SNNs with few timesteps can preserve short-input performance yet impair retrieval as context grows. 
Component replacements in LLaMA-2-7B converted with distribution-aware multi-granularity phase coding (DMPC) at eight timesteps identify post-Softmax few-spike encoding as a major recoverable bottleneck. 
Response diagnostics show that the zero-response region erases substantial attention mass carried by weak probabilities. 
Uniform downscaling can improve weak-input resolution at the expense of high-end coverage. 
We propose the Downstream-Calibrated Phase Neuron (DCPN) to repair both ends of the response at a fixed deployment budget, 
defined by timestep count and response-parameter storage. 
DCPN adjusts the final-phase threshold and readout to encode weak inputs and coordinates earlier readouts to support high-end coverage. 
It screens candidates by reconstructing attention-weighted value outputs and confirms them using validation negative log-likelihood in the progressively converted model. 
Across four LLaMA and Qwen models, DCPN consistently improves
long-context retrieval over DMPC at eight timesteps, with gains
extending to 64K contexts. On Qwen3-8B at 16K, DCPN improves
NeedleBench and RULER scores by 73.33 and 47.89 percentage points,
respectively. These improvements are accompanied by lower mean
perplexity across all four models and minimal changes in short-input
accuracy.
\end{abstract}

\section{Introduction}

\begin{figure*}[t]
\centering
\resizebox{1\textwidth}{!}{%
\begin{minipage}{\textwidth}
\centering
\begin{minipage}[t]{0.31\textwidth}\centering\scriptsize\textbf{(a) NeedleBench vs. length}\\
\includegraphics[width=\linewidth]{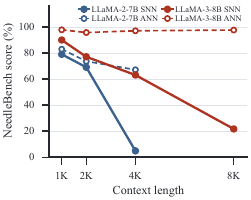}
\end{minipage}\hfill
\begin{minipage}[t]{0.31\textwidth}\centering\scriptsize\textbf{(b) PPL/QA vs. RULER (4K)}\\
\includegraphics[width=\linewidth]{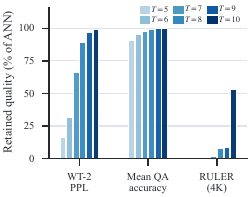}
\end{minipage}\hfill
\begin{minipage}[t]{0.31\textwidth}\centering\scriptsize\textbf{(c) RULER (4K) vs. timestep}\\
\includegraphics[width=\linewidth]{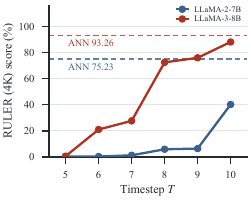}
\end{minipage}

\vspace{3pt}

\begin{minipage}[t]{0.31\textwidth}\centering\scriptsize\strut\textbf{(d) Intervention NLL recovery}\\
\includegraphics[width=\linewidth]{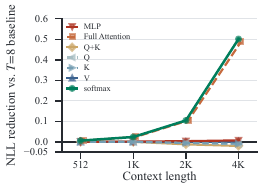}
\end{minipage}\hfill
\begin{minipage}[t]{0.31\textwidth}\centering\scriptsize\strut\textbf{(e) Erased attention mass}\\
\includegraphics[width=\linewidth]{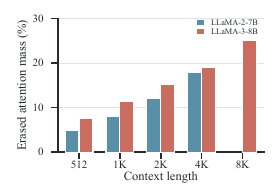}
\end{minipage}\hfill
\begin{minipage}[t]{0.31\textwidth}\centering\scriptsize\strut\textbf{(f) Probability vs. output error}\\
\includegraphics[width=\linewidth]{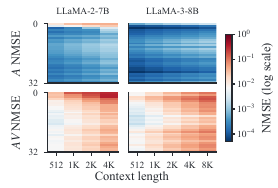}
\end{minipage}
\end{minipage}%
}
\caption{Context-amplified attention distortion in few-spike
conversion.
(a) NeedleBench performance deteriorates as context length
increases at $T=8$ \citep{DBLP:journals/corr/abs-2407-11963}.
(b) LLaMA-2-7B retains much of its ANN performance on
WikiText-2 perplexity \citep{DBLP:conf/iclr/MerityX0S17}
and four-task QA accuracy despite substantial retrieval
losses on RULER at 4K.
(c) RULER performance at 4K across different timestep
budgets, with ANN references.
(d) Component-wise interventions on LLaMA-2-7B reveal
post-Softmax encoding as a major source of recoverable
error. We replace individual components' FS responses
with $T'=10$ reference responses and measure the reduction
in NLL.
(e--f) As context length increases, more attention mass
is erased, accompanied by increasing reconstruction errors
in attention probabilities ($A$) and attention outputs
($AV$). Panel (f) shows layerwise NMSE for $A$ (top)
and $AV$ (bottom) on LLaMA-2-7B (left) and LLaMA-3-8B
(right), using a shared logarithmic color scale.
See Appendix~\ref{app:diagnostic-protocol} for details.}
\label{fig:problem-diagnosis}
\end{figure*}

Large language models (LLMs) have achieved remarkable performance
across a wide range of tasks
\citep{touvron2023,dubey2024}, yet their reliance on dense
computation makes inference computationally expensive.
Spiking neural networks (SNNs) offer a promising alternative
by communicating information through discrete spike events
\citep{DBLP:journals/nn/Maass97,zhou2026spikingformer,
wang2026spikcommander,sun2026spikeocc,sun2026spikingmot}.
The sparsity of these events enables event-driven computation
\citep{yao2023sdt,zhou2024qkformer,wang2026spikescr},
with the potential to reduce inference energy consumption on
suitable neuromorphic hardware
\citep{DBLP:journals/natmi/YinCB21,
DBLP:journals/ncs/SchumanKPMDK22}.

A practical approach to bringing these advantages to pretrained
LLMs is to convert artificial neural networks (ANNs) into SNNs.
In weight-preserving conversion, spiking neurons approximate
the activations of the pretrained model over a finite number
of timesteps while retaining its original weights.
Recent advances have extended ANN-to-SNN conversion from
Transformer architectures
\citep{hwang2024,huang2025,DBLP:conf/aaai/WangDWZWSZLXZ26}
to large language models
\citep{zheng2026,DBLP:conf/aaai/ChenSS26,guo2026csnd}.
Among these approaches, few-spike (FS) coding exploits both
spike timing and spike count to represent activations within
a short temporal window
\citep{DBLP:journals/natmi/StocklM21}.
Distribution-aware multi-granularity phase coding (DMPC)
further adapts the phase-neuron response to the activation
distributions of pretrained LLMs \citep{zheng2026}.
Although increasing the number of timesteps generally improves
approximation fidelity, it also increases temporal computation.
A central challenge is therefore to preserve the functional
behavior of the pretrained model under a limited timestep budget.

Conventional language modeling and question answering benchmarks
provide only a partial picture of conversion quality.
In particular, the accuracy of a converted model on short inputs
can remain close to that of its ANN counterpart even as its
ability to retrieve information from longer contexts deteriorates.
For example, at $T=8$, DMPC retains a mean accuracy of 67.00\%
on four conventional tasks for LLaMA-2-7B, compared with
67.30\% for the ANN. On RULER at 4K, however, its score drops
from 75.23\% to 5.80\%.
Similar degradation is observed as context length increases
on NeedleBench \citep{DBLP:journals/corr/abs-2407-11963}
and RULER \citep{DBLP:journals/corr/abs-2404-06654}
(Figure~\ref{fig:problem-diagnosis}(a--c)).

To understand where this degradation originates, we examine
how errors in different components of the converted model
affect its language modeling performance.
Starting from LLaMA-2-7B converted with DMPC at $T=8$,
we replace the FS responses of individual components with
their higher-timestep counterparts while keeping the rest
of the model unchanged.
At 4K, replacing only the post-Softmax response reduces
negative log-likelihood (NLL) by approximately as much as
replacing the entire attention block
(Figure~\ref{fig:problem-diagnosis}(d)).
This observation identifies the encoding of attention
probabilities as a major recoverable source of conversion error.

Why is post-Softmax encoding particularly sensitive to
context length?
As the context grows, attention can be distributed over
an increasing number of tokens, many of which receive
individually small probabilities.
Although each of these probabilities contributes little
on its own, their collective contribution to the
attention-weighted sum of value vectors can be substantial.
An FS neuron, however, maps all inputs within its
zero-response region to zero, effectively removing their
contributions from the attention output.
Across both LLaMA models, we observe that the amount of
erased attention mass and the resulting attention-output
distortion increase as the context grows from 512 tokens
to each model's native context limit
(Figure~\ref{fig:problem-diagnosis}(e--f)).
These observations motivate the following question:
\emph{Can a low-timestep spiking neuron preserve the
collective contribution of weak attention probabilities
without sacrificing the representation of salient ones?}

A natural solution is to lower the firing threshold so that
weak attention probabilities can trigger spikes.
However, a newly triggered spike may contribute a decoded
value much larger than the probability it represents.
Uniformly downscaling the neuron response can improve
resolution for weak inputs, but it also reduces the sum
of the readout coefficients and can limit the representation
of larger probabilities.
This creates a \emph{dual-endpoint conflict} between resolving
weak attention probabilities and maintaining sufficient
coverage of salient ones.

To address this conflict, we propose the
\emph{Downstream-Calibrated Phase Neuron} (DCPN), which
exploits the distinct roles of different phases in an FS neuron.
For weak inputs that fail to trigger earlier spikes,
the final phase provides an opportunity to recover their
contributions without affecting preceding spike decisions.
DCPN therefore adjusts the final-phase threshold and readout
to encode weak probabilities while coordinating earlier-phase
readouts to compensate for reduced high-end coverage.
This design retains the original timestep count and FS inference structure.

While this phase specialization provides the flexibility
to represent both weak and salient probabilities, selecting
an appropriate response requires considering how encoding
errors affect downstream computation.
In attention, the contribution of each probability depends
on its associated value vector. Consequently, two responses
with similar probability reconstruction errors can produce
substantially different attention outputs.
We therefore screen candidate responses by how accurately
they reconstruct the attention-weighted sum of value
vectors ($AV$).
Since local reconstruction quality does not always predict
model-level performance, we further evaluate shortlisted
candidates using validation NLL, sequentially incorporating
accepted responses and updating the inputs to subsequent
layers.

Our main contributions are summarized as follows.

\begin{itemize}

\item \textbf{We identify post-Softmax encoding as a major
recoverable bottleneck.}
Through component-wise interventions on LLaMA-2-7B and
response diagnostics across four LLaMA and Qwen models,
we show how the loss of individually weak attention
probabilities can lead to substantial distortion in
attention outputs as context length increases.

\item \textbf{We introduce DCPN to jointly address weak
attention loss and high-end coverage.}
By exploiting the distinct roles of the final and earlier
phases, DCPN improves the representation of weak probabilities
while compensating for reduced coverage of salient ones,
without increasing the timestep count or response-parameter
storage.

\item \textbf{We develop a two-stage downstream calibration procedure.}
We combine attention--value reconstruction with sequential
model-level confirmation, allowing each response to be
selected in the presence of previously accepted updates.

\item \textbf{We demonstrate substantial improvements across four models.}
At $T=8$, DCPN improves retrieval over DMPC on NeedleBench
and RULER, evaluated at context lengths of up to 64K and
16K, respectively. The improvements extend to multi-hop
question answering on Qwen3-8B, while mean perplexity
decreases across all four models.

\end{itemize}

\section{Related Work}

\subsection{Few-Spike and Distribution-Aware Conversion}

Few-spike (FS) conversion exploits both spike timing and
spike count to approximate continuous activations within
a limited number of timesteps
\citep{DBLP:journals/natmi/StocklM21}.
Phase coding assigns timestep-dependent readout values to
spikes, allowing identical spike counts to represent
different activation magnitudes.
To accommodate the diverse activation distributions in
LLMs, DMPC introduces multiple learnable bases and decouples
threshold, reset, and readout parameters, which are calibrated
on sampled activations with pretrained weights frozen
\citep{zheng2026}.

Extending spiking conversion to Transformers also requires
careful treatment of nonlinear operations.
Existing approaches explore expectation compensation
\citep{huang2025}, multi-basis exponential decay
\citep{DBLP:conf/aaai/WangDWZWSZLXZ26}, and fully
spike-driven LLM conversion \citep{DBLP:conf/aaai/ChenSS26}.
For attention, SpikedAttention introduces a winner-oriented
spike shift for Softmax \citep{hwang2024}, while other
methods dispense with Softmax altogether
\citep{guo2026bispikclm,zhou2026wta}.
Our work retains Softmax and focuses on the encoding of attention probabilities in FS neurons.

\subsection{Nonuniform Softmax Representation}

The highly nonuniform distribution of attention probabilities
makes it challenging to preserve both small and large values
under a limited representation budget.
This has motivated specialized quantization schemes, including
logarithmic representation in FQ-ViT \citep{lin2022},
two-scale quantization in TSPTQ-ViT \citep{tai2023},
and adaptive logarithmic grid spacing in AdaLog \citep{wu2024}.
Related work also addresses systematic attention biases
introduced by quantization in generative models
\citep{pandey2023}.
In sequential FS neurons, the same final-phase spike can
represent a weak input on its own or contribute to the
reconstruction of a larger input alongside earlier spikes.
This coupling motivates the coordinated adjustment of
phase readouts in DCPN.

\subsection{Downstream-Aware Calibration}

The impact of activation approximation errors depends on
how they propagate through subsequent computation.
In post-training quantization, PTQ4ViT incorporates
Hessian-guided calibration to account for differences
in error sensitivity \citep{yuan2022}.
In attention layers, errors in the probability matrix
are propagated through multiplication with the value
tensor. PTQ4SAM incorporates this dependency by evaluating
the reconstruction of attention-weighted value outputs
\citep{lv2024}.
Similarly, aespa considers attention-wise reconstruction
while retaining the efficiency of layer-wise quantization
\citep{kim2024}.
DCPN builds on this principle by combining local
attention-output reconstruction with sequential
model-level confirmation.

\section{Preliminaries}

Following DMPC \citep{zheng2026}, we represent each converted
activation using a few-spike (FS) phase neuron.
Given an input $x$ and a response configuration $\phi$, the
neuron generates a binary spike train over $T$ timesteps and
reconstructs the activation through phase-dependent readouts:
\begin{equation}
s_{1:T}=S_{\phi}(x),
\qquad
\widehat{x}=D_{\phi}(s_{1:T})\equiv F_{\phi}(x).
\end{equation}
For the nonnegative post-Softmax activations considered in
this work, the membrane potential is initialized with an
offset $v_0$ and evolves according to
\begin{equation}
u_1=x+v_0,\quad
s_t=\mathbf{1}[u_t>\theta_t],\quad
u_{t+1}=u_t-h_t s_t,\quad
F_\phi(x)=\sum_{t=1}^{T}d_t s_t,
\end{equation}
where $\theta_t$, $h_t$, and $d_t$ denote the firing threshold,
reset, and readout coefficients at phase $t$, respectively.
Each phase emits at most one spike.

DMPC assigns each phase $t$ to a coefficient group
$g_t\in\{1,\ldots,G\}$ and parameterizes its coefficients
using a shared scale $\tau$ and group-specific exponential
bases:
\begin{equation}
d_t=\tau(b^{d}_{g_t})^{-t},\qquad
h_t=\tau(b^{h}_{g_t})^{-t},\qquad
\theta_t=\tau(b^{\theta}_{g_t})^{-t}.
\end{equation}
Together, these parameters determine the input--output
response $F_\phi$ of the FS neuron.
DCPN modifies only the post-Softmax response parameters,
retaining the pretrained weights and the original FS
inference procedure.

\section{DCPN: Repairing Context-Amplified Attention Distortion}
\label{sec:method}

\begin{figure}[t]
\centering
\includegraphics[width=\linewidth]{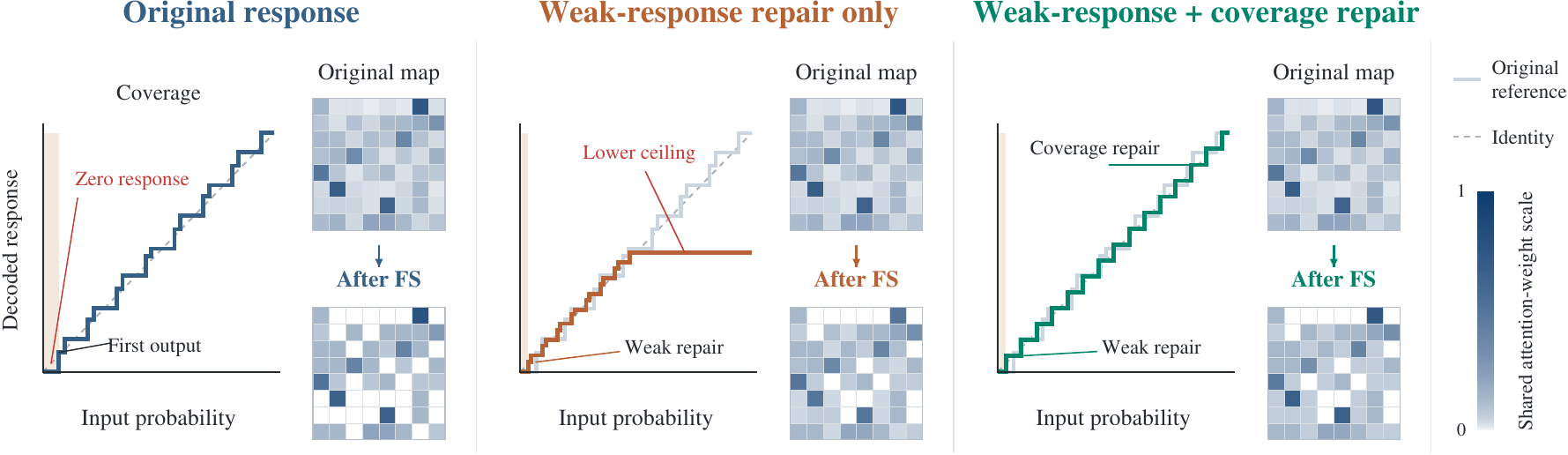}
\caption{Dual-endpoint response repair at a fixed timestep
budget with $G=2$.
The original FS response maps weak attention probabilities
to zero (left).
Weak-response repair improves their representation but
reduces high-end coverage (middle).
Coordinating earlier readouts compensates for this reduction
while retaining the improved weak response (right).
All maps share the same synthetic input and color scale,
without post-encoding renormalization. White denotes zero.}
\label{fig:response-design}
\end{figure}

Our goal is to preserve the contribution of weak attention
probabilities under a fixed timestep and response-parameter
budget.
We first examine how the shape of the FS neuron response
affects the reconstruction of weak and salient probabilities.
Based on this analysis, we introduce a dual-endpoint response
that exploits the distinct roles of different firing phases
(Figure~\ref{fig:response-design}).
We then calibrate the resulting responses according to their
effects on attention outputs and model-level performance.

\subsection{From Weak-Attention Loss to Response-Shape Repair}
\label{sec:response-characterization}

Consider $k$ weak attention probabilities, each with
magnitude $m/k$ and associated with similar value vectors
$v_i\approx\bar v$.
As $k$ increases, each probability becomes smaller, yet
their collective contribution to the attention output
remains approximately $m\bar v$.
If these probabilities fall within the zero-response region
of an FS neuron, this contribution is entirely lost.
Lowering the firing threshold allows them to trigger spikes,
but if each is reconstructed with the first nonzero output
$q_1$, their collective contribution becomes approximately
$kq_1\bar v$, leading to substantial
overestimation when $q_1\gg m/k$.

Preserving weak attention therefore requires control over
both the firing boundary and the magnitude of the decoded
response.
We characterize these properties by the upper boundary
$\beta_0$ of the initial zero-response interval and the first
nonzero output $q_1$.
Lowering $\beta_0$ allows weaker inputs to trigger spikes,
while calibrating $q_1$ controls their initial contribution
to the attention output.

\paragraph{The limitation of uniform scaling.}
A straightforward way to adjust both quantities is to
rescale the entire neuron response.
In exact arithmetic, uniformly scaling the thresholds,
resets, readouts, and initial potential by $r>0$ yields
\begin{equation}
F_{\phi_r}(x)=rF_\phi(x/r).
\label{eq:scale-coupling}
\end{equation}
For $0<r<1$, scaling shifts the firing boundary toward
smaller inputs and reduces the first nonzero output.
However, it also lowers the upper bound on the response
from $\sum_{t=1}^{T}d_t$ to $r\sum_{t=1}^{T}d_t$.
The maximum attainable on $[0,1]$ further depends on
which spike patterns are reachable.
Improving weak-input resolution through uniform scaling
can thus compromise high-end coverage, motivating separate
control over the two ends of the response.

\subsection{Tail-Targeted Repair with Complementary Coverage}
\label{sec:dual-endpoint}

The dynamics of FS neurons provide a way to address this trade-off.
While an early spike changes the membrane potential available
to subsequent phases, the final phase can recover weak inputs
without affecting preceding spike decisions.
We exploit this asymmetry through the two-group
parameterization, where the first $T-1$ phases
form the \emph{head} and the final phase forms the
\emph{tail}:
\begin{equation}
F_\phi(x)
=\underbrace{\sum_{t=1}^{T-1}d_t s_t}_{\text{head}}
+\underbrace{d_T\mathbf{1}[u_T>\theta_T]}_{\text{tail}}.
\label{eq:head-tail-response}
\end{equation}

\paragraph{Repairing the weak endpoint.}
For a weak input that triggers none of the head phases,
$u_T=x+v_0$, so its representation depends entirely on
the tail threshold and readout.
To improve resolution, we transfer the weak
endpoint $(\beta^{\mathrm{ref}},q^{\mathrm{ref}})$ of a
higher-timestep reference response to the tail:
\begin{equation}
\theta_T^*=\beta^{\mathrm{ref}}+v_0,
\qquad
d_T^*=a q^{\mathrm{ref}},\quad a>0.
\label{eq:weak-tail-targets}
\end{equation}
The threshold targets the reference firing boundary,
while the multiplier $a$ allows the first decoded output
to vary around the reference value.

\paragraph{Coordinating high-end coverage.}
The tail also contributes to larger inputs whenever their
residual potential
$u_T=x+v_0-\sum_{t=1}^{T-1}h_t s_t$
exceeds its threshold.
Reducing the tail readout can therefore diminish the
reconstructed values of inputs.
DCPN varies the overall response scale and,
for joint candidates, adjusts the head readout base $b$
to match the maximum response of the
source neuron:
\begin{equation}
\sum_{t=1}^{T-1}\tau b^{-t}+q_{\mathrm{tail}}
\approx R_{\max}^{\mathrm{src}},
\label{eq:head-compensation}
\end{equation}
where $q_{\mathrm{tail}}$ denotes the target tail readout.
Since sequential firing constrains the attainable spike
patterns, we further verify the realized maximum on the
deployment input grid.

\subsection{Downstream-Calibrated Response Selection}
\label{sec:selection}

\paragraph{Screening by attention--value reconstruction.}
For an attention matrix $A$ and its value
tensor $V$, replacing attention probabilities with their
FS responses introduces an output perturbation
\begin{equation}
\Delta O=(F_\phi(A)-A)V.
\label{eq:av-perturbation}
\end{equation}
For a single attention row represented as a column vector
$a$, let $e=F_\phi(a)-a$ denote its reconstruction error.
The corresponding output error satisfies
\begin{equation}
\Delta o=e^\top V,\qquad
\|\Delta o\|_2^2=e^\top VV^\top e.
\label{eq:value-geometry}
\end{equation}
The matrix $VV^\top$ captures the pairwise inner products
between value vectors.
Depending on their alignment, errors at different attention
positions can reinforce or partially cancel one another.
Consequently, similar reconstruction errors
can produce substantially different attention-output
distortions.

We therefore evaluate candidate responses directly through
attention--value reconstruction.
Given calibration pairs $(A_i,V_i)$ collected from the
current converted model with response configuration $\Phi$,
we score each candidate $\phi$ at site $l$ using
\begin{equation}
\mathcal L_{\mathrm{AV},l}(\phi;\Phi)
=\frac{\sum_i\|(F_\phi(A_i)-A_i)V_i\|_F^2}
{\sum_i\|A_iV_i\|_F^2}.
\label{eq:av-screening}
\end{equation}
We retain the best-performing candidates from the
weak-response, coverage, and joint construction families,
together with the current response, to form a shortlist
$\mathcal P_l$ (Appendix~\ref{app:selection-details}).

\paragraph{Confirming responses in the current model.}
Although local reconstruction captures the immediate effect
of encoding errors, subsequent layers can alter their impact
on model performance.
Local $AV$ error and validation NLL can consequently yield
different candidate rankings
(Appendix~\ref{app:candidate-ranking}).

We evaluate each candidate on the same
validation inputs, replacing only the response at site $l$
while retaining previously accepted updates.
The proposed response minimizes validation NLL:
\begin{equation}
\phi_l^{\mathrm{prop}}
=\arg\min_{\phi\in\mathcal P_l}
\mathcal L_{\mathrm{val}}\!\left(M_{\Phi_{l\leftarrow\phi}}\right).
\label{eq:model-confirmation}
\end{equation}
After each update that satisfies the acceptance criterion
in Appendix~\ref{app:acceptance}, we collect fresh $(A,V)$
pairs for subsequent sites.
This sequential procedure allows each response to be
calibrated on the activations produced by the previously
updated layers.

\section{Experiments}
\label{sec:experiments}

\subsection{Experimental Setup}
\label{sec:experimental-setup}

\paragraph{Models and baselines.}
We evaluate DCPN on LLaMA-2-7B and LLaMA-3-8B
\citep{touvron2023,dubey2024} and examine its generalization
to Qwen2.5-7B and Qwen3-8B
\citep{qwen2024qwen25,yang2025qwen3}.
Our primary comparison is with DMPC \citep{zheng2026}
at a fixed deployment budget of $T=8$.
Both methods share the same pretrained weights and FS
inference structure.
We use the corresponding pretrained ANNs as references
and additionally compare against SpikeLLM
\citep{xing2025spikellm}, LAS \citep{DBLP:conf/aaai/ChenSS26},
FAS \citep{chen2025fas}, and SpikedAttention \citep{hwang2024}
on the LLaMA models at their respective timestep budgets.

\paragraph{Evaluation tasks and protocols.}
We evaluate conventional language modeling and short-input
QA performance through perplexity and accuracy.
For long-context retrieval, we use NeedleBench
\citep{DBLP:journals/corr/abs-2407-11963} and RULER
\citep{DBLP:journals/corr/abs-2404-06654} within the native
LLaMA context windows and up to 64K and 16K, respectively,
on Qwen. We evaluate LongBench
\citep{DBLP:conf/acl/BaiLZL0HDLZHDTL24} to assess
more complex tasks.
All methods share prompts, generation settings, and scoring
rules within each model and length.
NeedleBench equally weights three task groups across
208 examples, while RULER averages 13 task scores.
Appendices~\ref{app:protocol}--\ref{app:benchmark-details}
detail the evaluation and calibration protocols.

\subsection{Conventional Benchmark Performance}
\label{sec:conventional-performance}

We begin with the conventional benchmarks.
As shown in Table~\ref{tab:conventional-main}, DCPN reduces
mean perplexity relative to DMPC on all four models.
The two methods achieve comparable short-input accuracy,
with differences below 0.3 percentage points across all
four models.
DCPN slightly improves accuracy on both LLaMA models,
while DMPC retains a small advantage on both Qwen models.

\begingroup
\setlength{\intextsep}{8pt}
\begin{table}[H]
\centering
\caption{Conventional benchmark performance.
DMPC and DCPN use $T=8$, with the pretrained ANNs as references.
Mean PPL and accuracy equally weight four corpora and
four QA tasks, respectively.
Bold indicates the better result between DMPC and DCPN.}
\label{tab:conventional-main}
\small
\setlength{\tabcolsep}{8pt}
\renewcommand{\arraystretch}{1.05}
\begin{tabular}{lccH@{\hspace{16pt}}ccH}
\toprule
 & \multicolumn{3}{c}{\textbf{Mean PPL $\downarrow$}}
 & \multicolumn{3}{c}{\textbf{Mean Acc. (\%, $\uparrow$)}} \\
\cmidrule(lr){2-4}\cmidrule(l){5-7}
Model & ANN & DMPC & DCPN & ANN & DMPC & DCPN \\
\midrule
LLaMA-2-7B
& 5.662 & 6.535 & \textbf{5.740}
& 67.30 & 67.00 & \textbf{67.28} \\
LLaMA-3-8B
& 6.792 & 6.970 & \textbf{6.909}
& 71.17 & 71.42 & \textbf{71.61} \\
Qwen2.5-7B
& 7.793 & 8.159 & \textbf{7.925}
& 70.31 & \textbf{72.41} & 72.26 \\
Qwen3-8B
& 7.748 & 8.540 & \textbf{8.248}
& 72.32 & \textbf{72.60} & 72.46 \\
\bottomrule
\end{tabular}
\end{table}
\endgroup

\subsection{Long-Context Retrieval}
\label{sec:length-recovery}
\label{sec:needlebench}
\label{sec:longbench}

\begin{table}[H]
\centering
\caption{Long-context retrieval performance on LLaMA models (\%, $\uparrow$).
Mean averages scores over the tested lengths within each
model's native context window.
Bold indicates the best converted model at the listed budgets.
$^{\dagger}$LLaMA-2-7B uses the eligible RULER subset at 1K
(Appendix~\ref{app:retrieval-protocol}).}
\label{tab:ruler-4k}
\label{tab:needlebench-length}
\label{tab:retrieval-main}
\small
\setlength{\tabcolsep}{4pt}
\renewcommand{\arraystretch}{1.05}
\begin{tabular}{cclcccccG{12pt}cccc}
\toprule
& & & \multicolumn{5}{c}{NeedleBench (\%, $\uparrow$)}
& \multicolumn{5}{c}{RULER (\%, $\uparrow$)} \\
\cmidrule(lr){4-8}\cmidrule(l){9-13}
& $T$ & Method
& 1K & 2K & 4K & 8K & Mean
& 1K$^{\dagger}$ & 2K & 4K & 8K & Mean \\
\midrule
& 2 & SpikeLLM
& 8.58 & 7.46 & 1.06 & -- & 5.70
& 16.09 & 9.26 & 4.29 & -- & 9.88 \\
& 16 & LAS
& 71.30 & 53.86 & 53.13 & -- & 59.43
& 88.65 & 79.62 & 41.39 & -- & 69.89 \\
& 16 & FAS
& 66.81 & 49.67 & 4.07 & -- & 40.18
& 83.92 & 72.43 & 31.77 & -- & 62.71 \\
& 40 & SpikedAttention
& 80.66 & 67.71 & 49.17 & -- & 65.85
& 89.71 & 76.12 & 37.31 & -- & 67.71 \\
& 8 & DMPC
& 79.10 & 69.14 & 4.89 & -- & 51.04
& 74.33 & 43.98 & 5.80 & -- & 41.37 \\
\rowcolor{DCPNshade}
\cellcolor{white} & 8 & DCPN (ours)
& \textbf{87.52} & \textbf{82.06} & \textbf{57.86}
& -- & \textbf{75.81}
& \textbf{90.21} & \textbf{80.21} & \textbf{44.49}
& -- & \textbf{71.64} \\
\cmidrule(l){2-13}
\multirow{-7}{*}{\rotatebox{90}{\textbf{LLaMA-2-7B}}}
& -- & ANN
& 83.01 & 73.75 & 67.22 & -- & 74.66
& 70.58 & 66.18 & 75.23 & -- & 70.66 \\
\midrule
& 2 & SpikeLLM
& 1.17 & 0.85 & 0.00 & 0.00 & 0.51
& 12.71 & 2.93 & 0.46 & 0.00 & 4.03 \\
& 16 & LAS
& 93.16 & 85.27 & 81.04 & 46.42 & 76.47
& 92.76 & 87.93 & 85.83 & \textbf{63.69} & 82.55 \\
& 16 & FAS
& 76.32 & 79.23 & 79.57 & 40.59 & 68.93
& 91.31 & 71.97 & 76.12 & 53.67 & 73.27 \\
& 40 & SpikedAttention
& 83.54 & 78.62 & 63.91 & 41.02 & 66.77
& 92.76 & 82.16 & 77.89 & 49.73 & 75.64 \\
& 8 & DMPC
& 90.08 & 77.19 & 63.18 & 21.74 & 63.05
& 94.35 & 91.46 & 72.57 & 36.91 & 73.82 \\
\rowcolor{DCPNshade}
\cellcolor{white} & 8 & DCPN (ours)
& \textbf{95.17} & \textbf{90.23} & \textbf{86.82}
& \textbf{59.81} & \textbf{83.01}
& \textbf{94.46} & \textbf{93.22} & \textbf{89.40}
& 61.35 & \textbf{84.61} \\
\cmidrule(l){2-13}
\multirow{-7}{*}{\rotatebox{90}{\textbf{LLaMA-3-8B}}}
& -- & ANN
& 97.92 & 95.83 & 97.16 & 97.73 & 97.16
& 94.15 & 94.22 & 93.26 & 91.55 & 93.30 \\
\bottomrule
\end{tabular}
\end{table}

Given the small differences in short-input accuracy,
we next examine whether DMPC and DCPN remain comparable
as the context length increases.

\paragraph{LLaMA.}
The advantage of DCPN over DMPC increases monotonically
with context length across both models and benchmarks
(Table~\ref{tab:retrieval-main}).
On LLaMA-3-8B, the two methods differ by only 0.19
percentage points in conventional QA accuracy and 0.11
points on RULER at 1K.
At 8K, their RULER gap widens to 24.44 points, while
the NeedleBench gap reaches 38.07 points.
Similarly, on LLaMA-2-7B, DCPN improves NeedleBench and
RULER by 52.97 and 38.69 points at 4K, respectively.
These differences in long-context retrieval are
obscured by conventional accuracy benchmarks.

Among the converted models in Table~\ref{tab:retrieval-main},
DCPN scores highest on NeedleBench at every tested length
on both LLaMA models.
It also leads on RULER except at 8K on LLaMA-3-8B,
where LAS ($T=16$) scores 63.69 compared with 61.35
for DCPN ($T=8$).
Despite these improvements, DCPN still trails the
pretrained ANNs at the longest tested lengths.
Appendix~\ref{app:longbench-details} reports additional
LongBench results within each model's native context window.

\begin{table}[H]
\centering
\caption{Long-context retrieval performance on Qwen models
at $T=8$ (\%, $\uparrow$).
Mean averages six context lengths for NeedleBench
(2K--64K) and four for RULER (2K--16K).
Bold indicates the better result between DMPC and DCPN.
The pretrained ANNs serve as references.}
\label{tab:qwen-transfer}
\small
\setlength{\tabcolsep}{3pt}
\renewcommand{\arraystretch}{1.05}
\begin{tabular}{clcccccccG{12pt}cccc}
\toprule
& & \multicolumn{7}{c}{NeedleBench (\%, $\uparrow$)}
& \multicolumn{5}{c}{RULER (\%, $\uparrow$)} \\
\cmidrule(lr){3-9}\cmidrule(l){10-14}
& Method
& 2K & 4K & 8K & 16K & 32K & 64K & Mean
& 2K & 4K & 8K & 16K & Mean \\
\midrule
& DMPC
& 91.02 & 81.80 & 50.95 & 0.00 & 0.00 & 0.38 & 37.36
& 91.30 & 75.35 & 40.94 & 1.36 & 52.24 \\
\rowcolor{DCPNshade}
\cellcolor{white} & DCPN (ours)
& \textbf{93.56} & \textbf{94.53} & \textbf{89.38}
& \textbf{60.17} & \textbf{93.24} & \textbf{26.81}
& \textbf{76.28}
& \textbf{93.75} & \textbf{87.83} & \textbf{75.26}
& \textbf{52.12} & \textbf{77.24} \\
\cmidrule(l){2-14}
\multirow{-3.5}{*}{\rotatebox[origin=c]{90}{\textbf{Qwen2.5}}}
& ANN
& 96.97 & 98.11 & 97.16 & 96.69 & 95.27 & 75.81 & 93.34
& 94.60 & 92.23 & 90.61 & 88.23 & 91.42 \\
\midrule
& DMPC
& \textbf{97.35} & \textbf{96.57} & 86.27
& 12.31 & 0.00 & 0.00 & 48.75
& 93.87 & 77.11 & 49.82 & 11.45 & 58.06 \\
\rowcolor{DCPNshade}
\cellcolor{white} & DCPN (ours)
& 96.21 & 95.93 & \textbf{95.72}
& \textbf{85.64} & \textbf{87.01} & \textbf{51.86}
& \textbf{85.40}
& \textbf{94.24} & \textbf{88.87} & \textbf{75.18}
& \textbf{59.34} & \textbf{79.41} \\
\cmidrule(l){2-14}
\multirow{-3.5}{*}{\rotatebox[origin=c]{90}{\textbf{Qwen3}}}
& ANN
& 96.69 & 96.29 & 93.84 & 94.22 & 93.52 & 89.38 & 93.99
& 95.33 & 93.95 & 93.62 & 92.15 & 93.76 \\
\bottomrule
\end{tabular}
\end{table}

\paragraph{Qwen.}
Extending the evaluation to Qwen reveals a reversal in
the relative performance of the two methods
(Table~\ref{tab:qwen-transfer}).
On Qwen3-8B, DMPC slightly outperforms DCPN on conventional
QA tasks and on NeedleBench at 2K and 4K.
This ranking reverses at 8K, with DCPN gaining a
73.33-point advantage at 16K.
At the same length, DCPN improves RULER by 50.76 and
47.89 points on Qwen2.5-7B and Qwen3-8B, respectively.

At 32K, DMPC scores zero on NeedleBench for both models.
DCPN restores retrieval scores to 93.24 on Qwen2.5-7B and
87.01 on Qwen3-8B, within 2.03 and 6.51 points of their
respective ANN references.
At 64K, DCPN continues to outperform DMPC, scoring 26.81
and 51.86, respectively, although substantial gaps to
the pretrained ANNs remain.

\FloatBarrier
\subsection{Long-Context Multi-Hop QA}
\label{sec:multihop-qa}

Multi-hop question answering requires retrieving relevant
evidence and integrating information across different
parts of the context.
To examine whether the retrieval gains extend to such
tasks, we evaluate Qwen3-8B on three multi-hop QA
benchmarks from LongBench
\citep{DBLP:conf/acl/BaiLZL0HDLZHDTL24}.

\begin{table}[htbp]
\centering
\caption{Multi-hop question answering on Qwen3-8B using
the official LongBench F1 metric (\%, $\uparrow$).
Each task contains 200 examples and contributes equally
to the mean.}
\label{tab:qwen3-multihop}
\small
\setlength{\tabcolsep}{8pt}
\renewcommand{\arraystretch}{1.05}
\begin{tabular}{lcccc}
\toprule
Method & HotpotQA & 2WikiMQA & MuSiQue & Mean \\
\midrule
ANN & 57.55 & 44.54 & 31.72 & 44.60 \\
DMPC ($T=8$) & 30.55 & 38.85 & 11.97 & 27.12 \\
\rowcolor{DCPNshade}
DCPN (ours, $T=8$)
& \textbf{43.71} & \textbf{40.29}
& \textbf{22.80} & \textbf{35.60} \\
\bottomrule
\end{tabular}
\end{table}

As shown in Table~\ref{tab:qwen3-multihop}, DCPN improves
F1 across all three tasks, raising the mean score from
27.12 to 35.60.
The largest gains occur on HotpotQA and MuSiQue, with
improvements of 13.16 and 10.83 points, respectively.
These results show that the benefits of preserving weak
attention extend beyond retrieval to more complex tasks
that require integrating evidence across long contexts.
Appendix~\ref{app:qwen3-multihop} provides the evaluation
details.

\subsection{Ablation Studies}
\label{sec:construction-ablation}
\label{sec:response-repair-ablation}
\label{sec:local-global-gap}

\subsubsection{Response Construction}

On LLaMA-2-7B, weak-response repair accounts for most of the
improvement in 4K NeedleBench performance (Table~\ref{tab:3}).
Weak-only raises the score from 4.89 to 50.28 and reduces
$AV$ NMSE from 0.0206 to 0.0045 on the 2K holdout windows.
While Coverage-only scores 10.45 at 4K, adding coverage repair
to Weak-only further improves the score to 57.86.
Under a comparable candidate budget, General search performs
best at 1K but falls to 2.10 at 4K.

\begingroup
\setlength{\intextsep}{6pt}
\begin{table}[H]
\centering
\caption{Response construction on LLaMA-2-7B at $T=8$.
We report WikiText-2 PPL and NeedleBench scores.
The mean equally weights the three context lengths.}
\label{tab:3}
\label{tab:needle-endpoint-ablation}
\small
\setlength{\tabcolsep}{8pt}
\renewcommand{\arraystretch}{1.0}
\begin{tabular}{lccccc}
\toprule
 & & \multicolumn{4}{c}{NeedleBench (\%, $\uparrow$)} \\
\cmidrule(l){3-6}
Construction & PPL $\downarrow$ & 1K & 2K & 4K & Mean \\
\midrule
DMPC & 6.108 & 79.10 & 69.14 & 4.89 & 51.04 \\
General search & 5.933 & \textbf{88.98} & 68.43 & 2.10 & 53.17 \\
Coverage-only & 5.737 & 73.84 & 73.19 & 10.45 & 52.49 \\
Weak-only & 5.552 & 84.02 & 76.14 & 50.28 & 70.15 \\
\rowcolor{DCPNshade}
Dual-endpoint & \textbf{5.515} & 87.52 & \textbf{82.06}
& \textbf{57.86} & \textbf{75.81} \\
\bottomrule
\end{tabular}
\end{table}
\endgroup

\subsubsection{Repair-Phase Placement}
\label{sec:repair-phase-placement}

To examine whether the temporal asymmetry of FS neurons
favors weak-attention repair in the final phase
(Section~\ref{sec:dual-endpoint}), we compare three repair
positions within an eight-timestep neuron.
Tail consistently outperforms Front and Middle across both
benchmarks and all tested lengths
(Table~\ref{tab:phase-position-ablation}).
At 4K, Tail improves NeedleBench by 3.18 and 4.60 percentage
points over Front and Middle, respectively.
Most of these gains come from single retrieval, where accuracy
improves by 7.27 and 10.00 points, respectively, despite
a decline in multi-reasoning accuracy
(Appendix~\ref{app:phase-placement-details}).

\begingroup
\setlength{\intextsep}{6pt}
\begin{table}[H]
\centering
\caption{Effect of weak-attention repair placement on
LLaMA-2-7B at $T=8$. DCPN assigns the repair to the final
phase (Tail). Mean scores equally weight the three context
lengths.}
\label{tab:phase-position-ablation}
\small
\setlength{\tabcolsep}{4pt}
\renewcommand{\arraystretch}{1.0}
\begin{tabular}{lccccG{12pt}ccc}
\toprule
 & \multicolumn{4}{c}{NeedleBench (\%, $\uparrow$)}
 & \multicolumn{4}{c}{RULER (\%, $\uparrow$)} \\
\cmidrule(lr){2-5}\cmidrule(l){6-9}
Repair phase & 1K & 2K & 4K & Mean & 1K & 2K & 4K & Mean \\
\midrule
Front ($t=1$)
& 84.30 & 79.87 & 54.68 & 72.95
& 86.57 & 78.26 & 43.65 & 69.49 \\
Middle ($t=4$)
& 84.15 & 79.26 & 53.26 & 72.22
& 86.67 & 78.05 & 43.53 & 69.42 \\
\rowcolor{DCPNshade}
\textbf{Tail} ($t=8$)
& \textbf{87.52} & \textbf{82.06}
& \textbf{57.86} & \textbf{75.81}
& \textbf{90.21} & \textbf{80.21}
& \textbf{44.49} & \textbf{71.64} \\
\bottomrule
\end{tabular}
\end{table}
\endgroup

\subsubsection{AV versus MSE Screening}
\label{sec:av-mse-screening}

To assess the benefit of accounting for value vectors during
response selection, we compare $AV$ and activation MSE screening
on LLaMA-2-7B using the same Dual-endpoint construction and
two forward confirmation passes (Table~\ref{tab:av-mse-main}).
Switching from MSE to $AV$ screening reduces WikiText-2 PPL
by only 0.006 but raises the mean NeedleBench score from
65.44 to 75.81. On RULER, MSE performs slightly better at 1K,
while $AV$ leads at 2K and 4K
(Appendix~\ref{app:av-mse-complete}).

\begingroup
\setlength{\intextsep}{6pt}
\setlength{\abovecaptionskip}{4pt}
\begin{table}[H]
\centering
\caption{$AV$ versus activation MSE screening on LLaMA-2-7B at
$T=8$. Both objectives use Dual-endpoint responses and two
forward confirmation passes. PPL is measured on WikiText-2.
Means equally weight the tested lengths. Bold indicates the
better score.}
\label{tab:av-mse-main}
\small
\setlength{\tabcolsep}{5pt}
\renewcommand{\arraystretch}{1.05}
\begin{tabular}{lcG{12pt}cccG{12pt}ccc}
\toprule
 & & \multicolumn{4}{c}{NeedleBench (\%, $\uparrow$)}
 & \multicolumn{4}{c}{RULER (\%, $\uparrow$)} \\
\cmidrule(lr){3-6}\cmidrule(l){7-10}
Objective & PPL $\downarrow$
& 1K & 2K & 4K & Mean
& 1K & 2K & 4K & Mean \\
\midrule
\rowcolor{DCPNshade}
AV
& \textbf{5.515}
& \textbf{87.52} & \textbf{82.06}
& \textbf{57.86} & \textbf{75.81}
& 90.21 & \textbf{80.21}
& \textbf{44.49} & \textbf{71.64} \\
MSE
& 5.521
& 70.87 & 72.31 & 53.13 & 65.44
& \textbf{90.67} & 77.66 & 41.47 & 69.93 \\
\bottomrule
\end{tabular}
\end{table}
\endgroup

\FloatBarrier
\subsection{Analysis of Weak-Attention Recovery}
\label{sec:paired-analysis}

To isolate response-level distortion, we evaluate DMPC and
DCPN on identical attention matrices and value tensors.
DCPN reduces erased attention mass and $AV$ NMSE across all
17 model--length pairs, with larger absolute reductions in
$AV$ NMSE at the longest evaluated contexts than at 1K
(Figure~\ref{fig:paired-response}).
At 16K, over 99\% of positive attention entries still produce
no spikes on both Qwen models, yet $AV$ NMSE decreases by
71.58\% on Qwen2.5-7B and 77.54\% on Qwen3-8B.
Attention-output reconstruction can thus improve substantially even
when most entries still map to zero.
Appendices~\ref{app:cross-model-diagnostics}
and~\ref{app:weak-mass-length} detail the diagnostics
and the contribution of each repair.

\begingroup
\setlength{\intextsep}{6pt}
\setlength{\abovecaptionskip}{5pt}
\begin{figure}[H]
\centering
\includegraphics[width=0.9\linewidth]{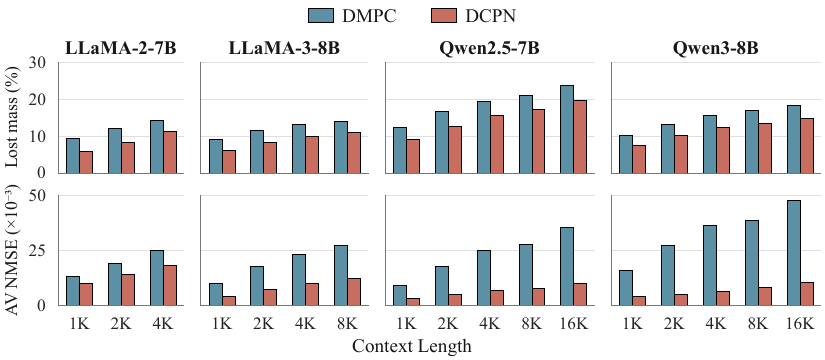}
\caption{Weak-attention loss (top) and attention-output
distortion (bottom) across four models at $T=8$.
DMPC and DCPN encode identical ANN attention matrices
with shared value tensors. The two rows report mean
erased probability mass per attention row and $AV$
NMSE, respectively. Lower is better for both metrics.}
\label{fig:paired-response}
\end{figure}
\endgroup

\subsection{Offline Calibration Cost and Theoretical Energy}
\label{sec:energy-analysis}

\paragraph{Offline calibration cost.}
At $T=8$, calibration requires 26.97--31.69 NVIDIA L20
GPU-hours per model, with the two post-Softmax search
passes accounting for 81.9--88.1\% of the total cost
(Appendix~\ref{app:offline-cost}).
Candidate screening and model-level confirmation are
performed offline, and the selected responses remain
fixed during inference.

\paragraph{Spike activity and theoretical energy.}
\label{sec:spike-activity}
Although recovering weak attention nearly doubles post-Softmax
spike events on LLaMA-2-7B at $T=8$, whole-model FS activity
increases by only 1.19\%, 1.33\%, and 2.01\% over DMPC at
1K, 2K, and 4K, respectively, consistently below the increases
from Weak-only repair (Table~\ref{tab:spike-activity-full}).
Following DMPC \citep{zheng2026}, we estimate inference energy
from MAC and spike-driven AC counts using 45\,nm operation
costs \citep{horowitz2014energy}.
Across both LLaMA models at $T=8$, DCPN remains within
0.23\% of DMPC in estimated energy while consuming an
estimated 45.97\% less energy than the ANN on LLaMA-3-8B
at 8K. These estimates exclude memory access and data
movement (Appendix~\ref{app:energy} and
Table~\ref{tab:energy-all-timesteps}).

\FloatBarrier
\section{Conclusion}

We identify a limitation of low-timestep ANN-to-SNN
conversion that becomes increasingly apparent as context
length grows. Spiking language models can retain
competitive short-input accuracy while losing the
collective contribution of weak attention probabilities
that fall below the firing threshold.
We introduce DCPN to recover this contribution by
specializing the final firing phase for weak inputs and
coordinating earlier readouts to compensate for reduced
high-end coverage.
Calibrated through attention--value reconstruction and
sequential model-level confirmation, DCPN reduces
attention-output distortion and improves long-context
retrieval across four LLaMA and Qwen models without
increasing the deployment timestep count or
response-parameter storage.
These results suggest that preserving long-context
capabilities requires attention to how individually
small encoding errors accumulate across tokens.
\clearpage
\section*{AI Use Statement}
AI tools assisted with identifying related literature and refining the discussion of experimental results. The authors take responsibility for the final content.

\bibliography{iclr2027_conference}
\bibliographystyle{iclr2027_conference}

\clearpage
\appendix

\section*{Appendix Contents}
\begingroup\small
\setlength{\parindent}{0pt}\setlength{\parskip}{2pt}
\smallskip\hyperref[app:protocol]{\textbf{\ref*{app:protocol}\enspace Experimental Setup and Evaluation Protocols}}\nobreak\dotfill\pageref*{app:protocol}\par
\hspace*{1.5em}\hyperref[app:conventional-protocol]{\ref*{app:conventional-protocol}\enspace Models and Conventional Evaluation}\nobreak\dotfill\pageref*{app:conventional-protocol}\par
\hspace*{1.5em}\hyperref[app:retrieval-protocol]{\ref*{app:retrieval-protocol}\enspace Benchmark Evaluation Protocols}\nobreak\dotfill\pageref*{app:retrieval-protocol}\par
\hspace*{1.5em}\hyperref[app:matched-protocol]{\ref*{app:matched-protocol}\enspace Data Separation and Baseline Provenance}\nobreak\dotfill\pageref*{app:matched-protocol}\par
\smallskip\hyperref[app:ablation-details]{\textbf{\ref*{app:ablation-details}\enspace DCPN Implementation and Calibration}}\nobreak\dotfill\pageref*{app:ablation-details}\par
\hspace*{1.5em}\hyperref[app:response-construction]{\ref*{app:response-construction}\enspace Response Characterization and Construction Details}\nobreak\dotfill\pageref*{app:response-construction}\par
\hspace*{1.5em}\hyperref[app:selection-details]{\ref*{app:selection-details}\enspace Candidate Pool and Shortlist}\nobreak\dotfill\pageref*{app:selection-details}\par
\hspace*{1.5em}\hyperref[app:acceptance]{\ref*{app:acceptance}\enspace Sequential Confirmation and Acceptance}\nobreak\dotfill\pageref*{app:acceptance}\par
\smallskip\hyperref[app:benchmark-details]{\textbf{\ref*{app:benchmark-details}\enspace Complete Benchmark Results}}\nobreak\dotfill\pageref*{app:benchmark-details}\par
\hspace*{1.5em}\hyperref[app:needlebench-results]{\ref*{app:needlebench-results}\enspace NeedleBench and RULER across Timesteps}\nobreak\dotfill\pageref*{app:needlebench-results}\par
\hspace*{1.5em}\hyperref[app:qwen3-multihop]{\ref*{app:qwen3-multihop}\enspace Qwen3 Long-Context Multi-Hop QA}\nobreak\dotfill\pageref*{app:qwen3-multihop}\par
\hspace*{1.5em}\hyperref[app:longbench-details]{\ref*{app:longbench-details}\enspace LongBench Results}\nobreak\dotfill\pageref*{app:longbench-details}\par
\hspace*{1.5em}\hyperref[app:conventional-results]{\ref*{app:conventional-results}\enspace Language Modeling and Short-Input Tasks}\nobreak\dotfill\pageref*{app:conventional-results}\par
\smallskip\hyperref[app:diagnostics]{\textbf{\ref*{app:diagnostics}\enspace Mechanism and Response Diagnostics}}\nobreak\dotfill\pageref*{app:diagnostics}\par
\hspace*{1.5em}\hyperref[app:localization]{\ref*{app:localization}\enspace Bottleneck Localization and Figure 1 Diagnostics}\nobreak\dotfill\pageref*{app:localization}\par
\hspace*{1.5em}\hyperref[app:cross-model-diagnostics]{\ref*{app:cross-model-diagnostics}\enspace Paired Response Repair across Four Models}\nobreak\dotfill\pageref*{app:cross-model-diagnostics}\par
\hspace*{1.5em}\hyperref[app:weak-mass-length]{\ref*{app:weak-mass-length}\enspace Response-Construction Diagnostics}\nobreak\dotfill\pageref*{app:weak-mass-length}\par
\smallskip\hyperref[app:calibration]{\textbf{\ref*{app:calibration}\enspace Ablation and Calibration Sensitivity}}\nobreak\dotfill\pageref*{app:calibration}\par
\hspace*{1.5em}\hyperref[app:endpoint-ablation]{\ref*{app:endpoint-ablation}\enspace Endpoint Ablation by Task Group}\nobreak\dotfill\pageref*{app:endpoint-ablation}\par
\hspace*{1.5em}\hyperref[app:phase-placement-details]{\ref*{app:phase-placement-details}\enspace Repair-Phase Placement}\nobreak\dotfill\pageref*{app:phase-placement-details}\par
\hspace*{1.5em}\hyperref[app:av-mse-complete]{\ref*{app:av-mse-complete}\enspace AV versus MSE Screening}\nobreak\dotfill\pageref*{app:av-mse-complete}\par
\hspace*{1.5em}\hyperref[sec:model-confirmation]{\ref*{sec:model-confirmation}\enspace Model-Level Confirmation}\nobreak\dotfill\pageref*{sec:model-confirmation}\par
\hspace*{1.5em}\hyperref[app:controlled-selection]{\ref*{app:controlled-selection}\enspace Controlled Candidate-Selection Diagnostics}\nobreak\dotfill\pageref*{app:controlled-selection}\par
\hspace*{1.5em}\hyperref[sec:calibration-length-transfer]{\ref*{sec:calibration-length-transfer}\enspace Calibration-Length Transfer}\nobreak\dotfill\pageref*{sec:calibration-length-transfer}\par
\hspace*{1.5em}\hyperref[app:calibration-data]{\ref*{app:calibration-data}\enspace Calibration-Data Sensitivity}\nobreak\dotfill\pageref*{app:calibration-data}\par
\smallskip\hyperref[app:deployment-cost]{\textbf{\ref*{app:deployment-cost}\enspace Calibration Cost and Inference Energy}}\nobreak\dotfill\pageref*{app:deployment-cost}\par
\hspace*{1.5em}\hyperref[app:offline-cost]{\ref*{app:offline-cost}\enspace Offline Calibration Cost}\nobreak\dotfill\pageref*{app:offline-cost}\par
\hspace*{1.5em}\hyperref[app:spike-activity]{\ref*{app:spike-activity}\enspace Spike Activity Measurement}\nobreak\dotfill\pageref*{app:spike-activity}\par
\hspace*{1.5em}\hyperref[app:energy]{\ref*{app:energy}\enspace Theoretical Energy Estimation}\nobreak\dotfill\pageref*{app:energy}\par
\endgroup
\clearpage

\section{Experimental Setup and Evaluation Protocols}
\label{app:protocol}

\subsection{Models and Conventional Evaluation}
\label{app:conventional-protocol}

\begin{table}[htbp]
\centering
\caption{Experimental configuration. The lower group applies specifically to the controlled response-selection experiment.}
\label{tab:experiment-configuration}
\small
\setlength{\tabcolsep}{6pt}
\renewcommand{\arraystretch}{1.12}
\begin{tabularx}{\linewidth}{l>{\raggedright\arraybackslash}X}
\toprule
Configuration & Setting \\
\midrule
Hardware & NVIDIA L20 GPUs for offline calibration \\
Models & LLaMA-2-7B; LLaMA-3-8B; Qwen2.5-7B; Qwen3-8B \\
Deployment timesteps & Main: $T=8$; additional LLaMA sweep: $T\in\{5,6,7\}$ \\
Reference timesteps & $T_{\mathrm{ref}}=T+2$: 7, 8, 9, 10 for deployment $T=5,6,7,8$ \\
Native context windows & 4K tokens (LLaMA-2-7B); 8K tokens (LLaMA-3-8B) \\
Response parameterization & Two coefficient groups ($G=2$): head and tail \\
Adaptation scope & Post-Softmax FS response coefficients \\
Pretrained weights & Fixed during response adaptation \\
Data separation & Disjoint calibration, model-level selection, and test sets \\
Paired comparisons & Same weights, tokenizer, inputs, timesteps, coefficient count and precision, and FS inference structure \\
\midrule
\multicolumn{2}{l}{\textbf{Controlled response-selection experiment}} \\
Model and timesteps & LLaMA-2-7B at $T=8$ \\
Execution precision & 16-bit floating point (FP16) \\
Calibration / local holdout & 16 / 8 windows \\
Sampled attention rows & 64 per layer per window \\
Stored response coefficients & Eight scalars per post-Softmax site \\
WikiText-2 test & 166 windows of 2K tokens; 339,802 predicted tokens \\
\bottomrule
\end{tabularx}
\end{table}

\textbf{Evaluation metrics.} Language modeling is measured on WikiText-2 \citep{DBLP:conf/iclr/MerityX0S17}, C4 \citep{DBLP:journals/jmlr/RaffelSRLNMZLL20}, RedPajama \citep{DBLP:conf/nips/WeberFAOAALNYAA24}, and Pile \citep{DBLP:journals/corr/abs-2101-00027} using perplexity. We compute corpus PPL by exponentiating the total NLL divided by the total number of predicted tokens. ARC-Challenge and ARC-Easy \citep{DBLP:journals/corr/abs-1803-05457}, PIQA \citep{DBLP:conf/aaai/BiskZLGC20}, and WinoGrande \citep{DBLP:conf/aaai/SakaguchiBBC20} measure downstream accuracy.

\FloatBarrier
\subsection{Benchmark Evaluation Protocols}
\label{app:retrieval-protocol}
\textbf{LLaMA retrieval.} NeedleBench and RULER use total input-plus-generation budgets of 1K, 2K and 4K for both models, plus 8K for LLaMA-3-8B (1K = 1,024 tokens). Within each model and length, configurations use the same untruncated inputs, generation settings and scoring rules. NeedleBench follows the official task content and evidence placement. Its macro score weights single retrieval (110 cases), multi-retrieval (10) and multi-reasoning (88) equally. These groups contain 10, 10, and 8 question/fact families, respectively. We score empty predictions according to the official rules. We pair configurations within each model and length and restrict cross-model comparisons to shared lengths.

\textbf{RULER.} We average 13 task scores equally across eight needle-in-a-haystack variants, variable tracking, common-word extraction, frequent-word extraction and two QA tasks. All configurations complete the 500 examples per task (6,500 total), except at LLaMA-2 1K, where each QA task has 128 eligible examples and the other 11 have 500 each (5,756 total). We pair inputs within each task, including variants of the same question family. The primary comparison uses 4K.

\textbf{LongBench.} We request up to 200 examples per task and keep only complete official prompts whose generation budgets also fit the native window. Tables~\ref{tab:longbench-l2-detail} and~\ref{tab:longbench-l3-detail} give the model-specific counts. Over the seven eligible tasks, $S_{\mathrm{LB}}=\sum_j n_j s_j/\sum_j n_j$ weights each official task score $s_j$ by its sample count $n_j$. English passage retrieval has zero weight.

\begin{table}[htbp]
\centering
\caption{Scored-sequence lengths for the four conventional accuracy tasks, in model-specific tokens. For each example, the reported length is the maximum across answer candidates using the same zero-shot prompt templates as evaluation. Special tokens are excluded. The four-task mean accuracy weights tasks equally, not by sample count.}
\label{tab:qa-input-lengths}
\small
\setlength{\tabcolsep}{3.5pt}
\renewcommand{\arraystretch}{1.12}
\begin{tabular}{lc*{4}{c}*{4}{c}}
\toprule
 & & \multicolumn{4}{c}{LLaMA-2-7B} & \multicolumn{4}{c}{LLaMA-3-8B} \\
\cmidrule(lr){3-6}\cmidrule(lr){7-10}
Task & $n$ & Mean & Median & P95 & Max & Mean & Median & P95 & Max \\
\midrule
PIQA & 1,838 & 43.22 & 35 & 100 & 297 & 36.77 & 30.5 & 83 & 244 \\
ARC-Easy & 2,376 & 37.89 & 33 & 74 & 207 & 32.91 & 28 & 64 & 163 \\
ARC-Challenge & 1,172 & 43.88 & 39 & 82 & 221 & 38.36 & 34 & 72 & 175 \\
WinoGrande & 1,267 & 25.64 & 25 & 34 & 45 & 22.04 & 21 & 30 & 37 \\
\bottomrule
\end{tabular}
\end{table}

\paragraph{Qwen retrieval protocols.}
Both Qwen models use NeedleBench at 2K, 4K, 8K, 16K, 32K and 64K (208 cases per length) and RULER at 2K, 4K, 8K and 16K (6,500 cases). Task counts and weights follow the full protocols above. Length includes the full prompt, static prefix and reserved generation budget. Within a model and length, ANN, DMPC and DCPN share examples, templates, generation settings and evaluator.

\paragraph{Qwen3 multi-hop QA.}
Appendix~\ref{app:qwen3-multihop} gives the LongBench F1 protocol and generation settings for HotpotQA, 2WikiMQA and MuSiQue.

\FloatBarrier
\subsection{Data Separation and Baseline Provenance}
\label{app:matched-protocol}
\textbf{Calibration and selection.} We draw calibration data from the first 90\% of the WikiText-2 training split and use the remaining 10\% for model-level selection. We reserve the test split for evaluation. With sampling seed 1, we use 16 calibration windows and eight local holdout windows of 2K tokens each. We sample 64 attention rows per layer per window and measure $AV$ NMSE on the holdout windows. The two forward passes visit every post-Softmax site.

\textbf{DMPC checkpoints.} At $T=8$, DCPN starts directly from the released LLaMA-2-7B and LLaMA-3-8B DMPC checkpoints, without refitting DMPC. We reproduced the unavailable $T=5$--7 baselines. Across three independent $T=8$ reproduction seeds, results differed from the released model by at most 1.57\% in WikiText-2 PPL and 0.63 points in mean four-task accuracy.

\label{app:calibration-scope}
\textbf{Deployment.} Table~\ref{tab:experiment-configuration} lists the timestep and storage constraints. We use two coefficient groups ($G=2$) with no additional spike cap. Even with a fixed FS inference graph, the choice of coefficients can change spike counts, synaptic operations and energy (Section~\ref{sec:energy-analysis}).

\section{DCPN Implementation and Calibration}
\label{app:ablation-details}

\subsection{Response Characterization and Construction Details}
\label{app:response-construction}
For response characterization, let $\mathcal X$ be a finite ordered nonnegative deployment input grid containing zero and supported values up to one. For responses with $F_\phi(0)=0$ and at least one positive output on this grid, define
\begin{equation}
\begin{aligned}
x_+(\phi)&=\min\{x\in\mathcal X:F_\phi(x)>0\},\\
\beta_0(\phi)&=\max\{x\in\mathcal X:x<x_+(\phi)\},\\
q_1(\phi)&=F_\phi(x_+(\phi)),\qquad
R_{\max}(\phi;\mathcal X)=\max_{x\in\mathcal X}F_\phi(x).
\end{aligned}
\label{eq:response-descriptors}
\end{equation}
For one attention row $a$, erased mass is
\begin{equation}
\mathcal M_{\mathrm{erase}}(a;\phi)
=\sum_j a_j\mathbf{1}[a_j>0]\mathbf{1}[F_\phi(a_j)=0].
\label{eq:erased-mass}
\end{equation}

For weak-response construction, the tail threshold is placed around $\beta^{\mathrm{ref}}+v_0$, and the target readout is $q^*=a q^{\mathrm{ref}}$. In exact arithmetic, the corresponding readout parameter is
\begin{equation}
b_{\mathrm{tail}}^{d,*}=\left(\frac{\tau}{q^*}\right)^{1/T}.
\label{eq:tail-readout-parameter}
\end{equation}
The implementation searches neighboring representable bases and retains responses whose realized $(\beta_0,q_1)$ best match the intended weak endpoint. For coverage construction, threshold, reset, readout, and explicit initial-potential scales follow $\tau'=r\tau$. Joint candidates can adjust the head readout to target the source maximum. We measure $R_{\max}$ on the deployment grid because sequential thresholds and resets can make the coefficient-sum bound unattainable.

\textbf{Head-readout compensation.} After setting the weak-end target $q_{\mathrm{tail}}$ from the higher-timestep reference, the head readout solves
\[
\sum_{t=1}^{T-1}\tau b^{-t}+q_{\mathrm{tail}}\approx R_{\max}(\mathrm{source}).
\]
We use 80 bisection iterations over $b\in[1.01,8]$ and verify the resulting FP16 response maximum.

For fixed $T$, induction over the FS recurrence gives $u_t^{(r)}(x)=r u_t(x/r)$ in exact arithmetic. The spike decisions therefore match those of the original neuron at $x/r$. Scaling the readouts gives Eq.~\ref{eq:scale-coupling}. We check the realized mappings for finite-precision effects.

\subsection{Candidate Pool and Shortlist}
\label{app:selection-details}
At each post-Softmax site $l$, the structured pool includes native, range, weak-end, and joint candidates, using the existing phase coefficients at fixed $T$, $G$, and parameter count. The complete range-scale grid is
\[
\begin{split}
\mathcal R=\{&0.5,0.55,0.6,0.65,0.7,0.75,0.8,0.85,0.9,1.0,\\
            &1.1,1.2,1.3,1.4,1.5,1.75,2.0,2.5,3.0,4.0\},
\end{split}
\]
and the weak-end multiplier grid is
\[
\mathcal A=\{0.35,0.5,0.7,0.85,1.0,1.15,1.3,1.5,1.75,2.0,2.5,3.0,4.0\}.
\]
The 20 range scales and 13 weak-end factors define 260 joint settings. Identical realized response mappings are removed, and the current response is always retained. For the candidate-count control, the structured bank has 259 non-current candidates plus the current response at $r=a=1$, whereas general search has 260 non-current candidates.

For each family $\mathcal C_l^f$, $\operatorname{Best}_2$ keeps up to two distinct candidates with the lowest screening loss. We include at most one native candidate $\mathcal N_l$ and always retain the current response.
\begin{equation}
\mathcal P_l
=\{\phi_l^{\mathrm{current}}\}\cup\mathcal N_l
\cup\!\!\bigcup_{f\in\{\mathrm{weak},\mathrm{cov},\mathrm{dual}\}}
\operatorname{Best}_2\!\left(\mathcal C_l^f;\mathcal L_{\mathrm{AV},l}\right).
\label{eq:family-shortlist}
\end{equation}
We use $m=2$ for both objectives. MSE screening changes only the local loss.

\paragraph{General-search sampling.}
We draw 260 multiplier configurations (seed 42) and reuse them across layers, applying each to the source parameters of that layer. We sample independently across parameters and coefficient groups.
\[
\begin{aligned}
 s_\tau&\sim\operatorname{LogUniform}[0.5,2],\\
 s_{d_g},s_{h_g},s_{\theta_g}&\sim\exp\bigl(\mathcal U[-0.35,0.35]\bigr),\\
 s_{v_0}&\sim\exp\bigl(\mathcal U[-1,1]\bigr).
\end{aligned}
\]
We clip the resulting $d_g,h_g,\theta_g$ bases to $[1.05,8]$. Both searches use $AV$ screening, the same confirmation budget and two forward passes with activation recapture. Their candidate spaces and sampling distributions differ.
\par

\subsection{Sequential Confirmation and Acceptance}
\label{app:acceptance}
We accept a proposal only if the upper endpoint of the paired 95\% confidence interval for candidate-minus-current validation NLL is below $-\delta$ with $\delta=0$. Otherwise, we retain the current response. We use 20,000 block-bootstrap resamples of the selection split with block size four. In both forward passes, we refresh $(A,V)$ for later sites after each accepted update. The four schedules in Table~\ref{tab:confirmation-schedule} use the same construction and screening rules (Section~\ref{sec:selection}). Both sequential orders, forward ($1\!\rightarrow\!L$) and reverse ($L\!\rightarrow\!1$), refresh these pairs from the current model.

\section{Complete Benchmark Results}
\label{app:benchmark-details}

\subsection{NeedleBench and RULER across Timesteps}
\label{app:needlebench-results}
Tables~\ref{tab:needlebench-full} and~\ref{tab:ruler-full} compare DMPC and DCPN on identical examples at each length (Appendix~\ref{app:retrieval-protocol}). DMPC at $T=9,10$ and ANN serve as references. Table~\ref{tab:public-method-ppl} reports WikiText-2 PPL for the public methods in Table~\ref{tab:retrieval-main}.

\begingroup
\setlength{\intextsep}{6pt}
\begin{table}[H]
\centering
\caption{NeedleBench macro scores (\%, $\uparrow$) on 208 cases per length. Mean averages the lengths shown.}
\label{tab:needlebench-full}
\small
\setlength{\tabcolsep}{6.5pt}
\renewcommand{\arraystretch}{1.12}
\begin{tabular}{clccccG{17pt}cccc}
\toprule
& & \multicolumn{9}{c}{NeedleBench (\%, $\uparrow$)} \\
\cmidrule(l){3-11}
& & \multicolumn{4}{c}{\textbf{LLaMA-2-7B}} & \multicolumn{5}{c}{\textbf{LLaMA-3-8B}} \\
\cmidrule(lr){3-6}\cmidrule(lr){7-11}
$T$ & Method & 1K & 2K & 4K & Mean & 1K & 2K & 4K & 8K & Mean \\
\midrule
5 & DMPC & 5.24 & 0.13 & 0.25 & 1.87 & 0.13 & 0.00 & 0.00 & 0.00 & 0.03 \\
\rowcolor{DCPNshade}
\cellcolor{white} & DCPN (ours) & \textbf{24.39} & \textbf{0.40} & \textbf{0.76} & \textbf{8.52} & \textbf{1.96} & \textbf{1.55} & 0.00 & 0.00 & \textbf{0.88} \\
\addlinespace[2pt]
6 & DMPC & 48.66 & 1.06 & 0.13 & 16.62 & 62.35 & 25.04 & 1.29 & 0.76 & 22.36 \\
\rowcolor{DCPNshade}
\cellcolor{white} & DCPN (ours) & \textbf{71.25} & \textbf{55.53} & \textbf{8.62} & \textbf{45.13} & \textbf{88.83} & \textbf{79.62} & \textbf{45.25} & \textbf{17.27} & \textbf{57.74} \\
\addlinespace[2pt]
7 & DMPC & 79.62 & 32.55 & 0.00 & 37.39 & 76.57 & 39.01 & 8.56 & 0.38 & 31.13 \\
\rowcolor{DCPNshade}
\cellcolor{white} & DCPN (ours) & \textbf{85.27} & \textbf{83.39} & \textbf{23.55} & \textbf{64.07} & \textbf{93.45} & \textbf{85.04} & \textbf{71.29} & \textbf{36.24} & \textbf{71.51} \\
\addlinespace[2pt]
8 & DMPC & 79.10 & 69.14 & 4.89 & 51.04 & 90.08 & 77.19 & 63.18 & 21.74 & 63.05 \\
\rowcolor{DCPNshade}
\cellcolor{white} & DCPN (ours) & \textbf{87.52} & \textbf{82.06} & \textbf{57.86} & \textbf{75.81} & \textbf{95.17} & \textbf{90.23} & \textbf{86.82} & \textbf{59.81} & \textbf{83.01} \\
\midrule
9 & DMPC & 87.71 & 77.31 & 14.19 & 59.74 & 87.37 & 77.27 & 65.64 & 31.46 & 65.44 \\
10 & DMPC & 83.47 & 75.42 & 49.91 & 69.60 & 91.17 & 86.52 & 84.56 & 54.29 & 79.14 \\
-- & ANN & 83.01 & 73.75 & 67.22 & 74.66 & 97.92 & 95.83 & 97.16 & 97.73 & 97.16 \\
\bottomrule
\end{tabular}
\end{table}

\begin{table}[H]
\centering
\caption{RULER macro scores (\%, $\uparrow$). $^{\dagger}$LLaMA-2 at 1K uses 5,756 eligible cases.}
\label{tab:ruler-full}
\small
\setlength{\tabcolsep}{6.5pt}
\renewcommand{\arraystretch}{1.12}
\begin{tabular}{clccccG{17pt}cccc}
\toprule
& & \multicolumn{9}{c}{RULER (\%, $\uparrow$)} \\
\cmidrule(l){3-11}
& & \multicolumn{4}{c}{\textbf{LLaMA-2-7B}} & \multicolumn{5}{c}{\textbf{LLaMA-3-8B}} \\
\cmidrule(lr){3-6}\cmidrule(l){7-11}
$T$ & Method & 1K$^{\dagger}$ & 2K & 4K & Mean & 1K & 2K & 4K & 8K & Mean \\
\midrule
5 & DMPC & 14.34 & 3.14 & 0.21 & 5.90 & 6.07 & 1.17 & 0.47 & 0.12 & 1.96 \\
\rowcolor{DCPNshade}
\cellcolor{white} & DCPN (ours) & \textbf{29.14} & \textbf{7.62} & \textbf{1.87} & \textbf{12.88} & \textbf{14.90} & \textbf{5.27} & \textbf{6.90} & \textbf{1.10} & \textbf{7.04} \\
\addlinespace[2pt]
6 & DMPC & 39.15 & 5.42 & 0.21 & 14.93 & 74.77 & 36.34 & 20.99 & 8.82 & 35.23 \\
\rowcolor{DCPNshade}
\cellcolor{white} & DCPN (ours) & \textbf{72.68} & \textbf{45.91} & \textbf{4.85} & \textbf{41.15} & \textbf{91.12} & \textbf{79.78} & \textbf{58.49} & \textbf{29.34} & \textbf{64.68} \\
\addlinespace[2pt]
7 & DMPC & 69.86 & 26.43 & 1.17 & 32.49 & 89.91 & 71.06 & 27.63 & 9.25 & 49.46 \\
\rowcolor{DCPNshade}
\cellcolor{white} & DCPN (ours) & \textbf{85.25} & \textbf{61.23} & \textbf{7.17} & \textbf{51.22} & \textbf{92.13} & \textbf{87.91} & \textbf{77.26} & \textbf{51.01} & \textbf{77.08} \\
\addlinespace[2pt]
8 & DMPC & 74.33 & 43.98 & 5.80 & 41.37 & 94.35 & 91.46 & 72.57 & 36.91 & 73.82 \\
\rowcolor{DCPNshade}
\cellcolor{white} & DCPN (ours) & \textbf{90.21} & \textbf{80.21} & \textbf{44.49} & \textbf{71.64} & \textbf{94.46} & \textbf{93.22} & \textbf{89.40} & \textbf{61.35} & \textbf{84.61} \\
\midrule
9 & DMPC & 83.51 & 61.94 & 6.34 & 50.60 & 94.40 & 92.29 & 76.08 & 47.49 & 77.57 \\
10 & DMPC & 90.46 & 79.07 & 40.20 & 69.91 & 94.46 & 93.45 & 88.23 & 65.61 & 85.44 \\
-- & ANN & 70.58 & 66.18 & 75.23 & 70.66 & 94.15 & 94.22 & 93.26 & 91.55 & 93.30 \\
\bottomrule
\end{tabular}
\end{table}
\endgroup

\textbf{NeedleBench.} At 8K on LLaMA-3, DCPN ($T=8$) scores 59.81 versus 54.29 for DMPC ($T=10$) but falls short of ANN. On LLaMA-2, DCPN ($T=8$) outperforms DMPC ($T=10$) at all three lengths and ANN at 1K and 2K. It trails ANN by 9.36 points at 4K.

\textbf{RULER.} At 4K, DCPN at $T=8$ outperforms DMPC at $T=10$ on LLaMA-2 (44.49 versus 40.20). On LLaMA-3, DCPN at $T=7$ also exceeds DMPC at $T=9$ (77.26 versus 76.08).

\subsection{Qwen3 Long-Context Multi-Hop QA}
\label{app:qwen3-multihop}
We use the official LongBench v1 prompts for HotpotQA, 2WikiMQA and MuSiQue \citep{DBLP:conf/acl/BaiLZL0HDLZHDTL24}. ANN, DMPC and DCPN receive identical untruncated prompts (1,018--17,898 tokens). The converted models use the main $T=8$, $G=2$ checkpoints without an extra spike cap. We use greedy decoding with batch size one, full-prompt prefill, native EOS and a 32-token generation limit. We score all 1,800 paired predictions, including empty answers, using official F1 (0--100).

\FloatBarrier
\subsection{LongBench Results}
\label{app:longbench-details}
Tables~\ref{tab:longbench-l2-detail} and~\ref{tab:longbench-l3-detail} cover 343 and 765 examples, respectively. ANN, DMPC and DCPN use the same complete prompts per model. These comparisons apply within each model's eligible subset.

The official metrics are classification score for TREC, QA F1 for TriviaQA, Qasper, and HotpotQA, ROUGE for SAMSum and GovReport, and code similarity for LCC.

\begin{table}[H]
\centering
\caption{LongBench scores (\%, $\uparrow$) for LLaMA-2-7B within its native 4K window. The mean weights tasks by sample count $n$. No English passage retrieval example fits this window.}
\label{tab:longbench-l2-detail}
\small
\setlength{\tabcolsep}{1.7pt}
\renewcommand{\arraystretch}{1.05}
\begin{tabular}{lc c *{4}{cH} cc}
\toprule
& & & \multicolumn{2}{c}{$T=5$} & \multicolumn{2}{c}{$T=6$} & \multicolumn{2}{c}{$T=7$} & \multicolumn{2}{c}{$T=8$} & \multicolumn{2}{c}{DMPC} \\
\cmidrule(lr){4-5}\cmidrule(lr){6-7}\cmidrule(lr){8-9}\cmidrule(lr){10-11}\cmidrule(lr){12-13}
Task & $n$ & ANN & DMPC & DCPN & DMPC & DCPN & DMPC & DCPN & DMPC & DCPN & $T=9$ & $T=10$ \\
\midrule
TREC                 & 33  & 66.67 & 9.09 & 12.12 & 0.00 & 45.45 & 9.09 & 54.55 & 42.42 & 60.61 & 60.61 & 57.58 \\
TriviaQA             & 21  & 88.89 & 0.00 & 2.15  & 1.19 & 12.61 & 17.79 & 55.56 & 38.62 & 85.19 & 66.27 & 75.96 \\
SAMSum               & 25  & 34.22 & 0.31 & 0.67  & 0.69 & 25.67 & 2.72 & 31.42 & 20.37 & 32.20 & 21.80 & 33.43 \\
Qasper               & 52  & 10.39 & 2.51 & 2.92  & 2.35 & 6.83  & 1.38 & 4.59  & 4.84  & 8.63  & 5.02  & 5.44  \\
HotpotQA             & 3   & 0.00  & 2.67 & 7.41  & 0.00 & 31.67 & 10.53 & 5.56 & 10.26 & 9.88  & 19.59 & 2.47  \\
GovReport            & 9   & 28.47 & 5.48 & 3.79  & 2.55 & 10.97 & 2.71 & 15.27 & 13.15 & 17.93 & 15.20 & 18.67 \\
LCC                  & 200 & 68.48 & 34.34 & 34.35 & 34.94 & 58.20 & 49.99 & 61.09 & 57.49 & 65.47 & 64.65 & 65.28 \\
\midrule
Weighted mean       & 343 & 56.60 & 21.47 & 21.98 & 20.92 & 42.55 & 31.68 & 47.71 & 42.62 & 53.43 & 50.51 & 52.03 \\
\bottomrule
\end{tabular}
\end{table}

\begin{table}[H]
\centering
\caption{LongBench scores (\%, $\uparrow$) for LLaMA-3-8B within its native 8K window. The mean weights tasks by sample count $n$. No English passage retrieval example fits this window.}
\label{tab:longbench-l3-detail}
\small
\setlength{\tabcolsep}{1.7pt}
\renewcommand{\arraystretch}{1.05}
\begin{tabular}{lc c *{4}{cH} cc}
\toprule
& & & \multicolumn{2}{c}{$T=5$} & \multicolumn{2}{c}{$T=6$} & \multicolumn{2}{c}{$T=7$} & \multicolumn{2}{c}{$T=8$} & \multicolumn{2}{c}{DMPC} \\
\cmidrule(lr){4-5}\cmidrule(lr){6-7}\cmidrule(lr){8-9}\cmidrule(lr){10-11}\cmidrule(lr){12-13}
Task & $n$ & ANN & DMPC & DCPN & DMPC & DCPN & DMPC & DCPN & DMPC & DCPN & $T=9$ & $T=10$ \\
\midrule
TREC                 & 127 & 74.02 & 2.36 & 8.66  & 22.05 & 56.69 & 33.86 & 66.14 & 65.35 & 72.44 & 69.29 & 71.65 \\
TriviaQA             & 59  & 85.25 & 2.81 & 5.87  & 36.57 & 79.79 & 61.02 & 84.75 & 84.12 & 83.90 & 86.16 & 86.16 \\
SAMSum               & 84  & 43.74 & 0.29 & 2.29  & 7.19  & 34.02 & 14.51 & 38.59 & 40.23 & 44.58 & 43.78 & 44.49 \\
Qasper               & 186 & 14.35 & 0.58 & 3.68  & 7.17  & 9.80  & 7.47  & 13.96 & 11.38 & 12.16 & 11.35 & 11.72 \\
HotpotQA             & 29  & 13.61 & 0.69 & 0.00  & 8.32  & 12.31 & 9.84  & 11.82 & 9.45  & 14.15 & 12.66 & 12.19 \\
GovReport            & 80  & 31.07 & 1.21 & 7.22  & 19.92 & 29.97 & 19.48 & 28.23 & 28.26 & 31.76 & 29.87 & 31.89 \\
LCC                  & 200 & 70.48 & 31.60 & 38.41 & 43.35 & 62.66 & 55.07 & 65.61 & 64.82 & 68.23 & 64.65 & 67.04 \\
\midrule
Weighted mean       & 765 & 49.35 & 9.20 & 13.83 & 22.75 & 41.67 & 30.54 & 45.70 & 44.78 & 48.04 & 46.22 & 47.60 \\
\bottomrule
\end{tabular}
\end{table}

\FloatBarrier
\subsection{Language Modeling and Short-Input Tasks}
\label{app:conventional-results}

Tables~\ref{tab:qwen-conventional-full}--\ref{tab:2} give per-task and per-corpus scores. We weight tasks and corpora equally within each metric and compute accuracy changes before rounding. Shading marks DCPN. In the LLaMA sweeps, bold marks the better score at each matched timestep.

\begin{table}[htbp]
\centering
\caption{Complete conventional benchmark results for Qwen models. DMPC and DCPN use $T=8$. WG denotes WinoGrande, WT-2 denotes WikiText-2, and RP denotes RedPajama.}
\label{tab:qwen-conventional-full}
\small
\setlength{\tabcolsep}{3.7pt}
\renewcommand{\arraystretch}{1.12}
\begin{tabular}{llcccccG{12pt}cccc}
\toprule
 & & \multicolumn{5}{c}{\textbf{Accuracy (\%, $\uparrow$)}} & \multicolumn{5}{c}{\textbf{Perplexity ($\downarrow$)}} \\
\cmidrule(lr){3-7}\cmidrule(l){8-12}
Model & Method & ARC-C & ARC-E & PIQA & WG & Mean & WT-2 & C4 & RP & Pile & Mean \\
\midrule
Qwen2.5-7B & ANN & 51.11 & 77.36 & 79.82 & 72.93 & 70.31 & 6.849 & 10.71 & 7.911 & 5.701 & 7.793 \\
 & DMPC & 55.63 & 81.36 & 80.52 & 72.14 & 72.41 & 7.215 & 11.23 & 8.265 & 5.927 & 8.159 \\
\rowcolor{DCPNshade}
\cellcolor{white} & DCPN & 55.80 & 80.98 & 80.74 & 71.51 & 72.26 & 6.992 & 10.88 & 8.040 & 5.786 & 7.925 \\
\midrule
Qwen3-8B & ANN & 56.91 & 80.09 & 79.33 & 72.93 & 72.32 & 6.995 & 10.57 & 7.895 & 5.532 & 7.748 \\
 & DMPC & 56.74 & 80.13 & 79.27 & 74.27 & 72.60 & 7.768 & 11.68 & 8.689 & 6.024 & 8.540 \\
\rowcolor{DCPNshade}
\cellcolor{white} & DCPN & 56.83 & 79.88 & 79.16 & 73.95 & 72.46 & 7.459 & 11.26 & 8.418 & 5.853 & 8.248 \\
\bottomrule
\end{tabular}
\end{table}

\begin{table}[htbp]
\centering
\caption{LLaMA perplexity ($\downarrow$) by corpus and timestep. Mean averages the four corpus PPL values.}
\label{tab:1}
\small
\setlength{\tabcolsep}{2pt}
\renewcommand{\arraystretch}{1.13}
\begin{tabularx}{\linewidth}{cl*{10}{>{\centering\arraybackslash}X}}
\toprule
& & \multicolumn{5}{c}{\textbf{LLaMA-2-7B}} & \multicolumn{5}{c}{\textbf{LLaMA-3-8B}} \\
\cmidrule(lr){3-7}\cmidrule(l){8-12}
$T$ & Method & \multicolumn{1}{c}{WT-2} & \multicolumn{1}{c}{C4} & \multicolumn{1}{c}{RP} & \multicolumn{1}{c}{Pile} & \multicolumn{1}{c}{Mean} & \multicolumn{1}{c}{WT-2} & \multicolumn{1}{c}{C4} & \multicolumn{1}{c}{RP} & \multicolumn{1}{c}{Pile} & \multicolumn{1}{c}{Mean} \\
\midrule
5 & DMPC & 34.16 & 32.53 & 23.27 & 17.04 & 26.75 & 40.91 & 52.25 & 40.83 & 27.94 & 40.48 \\
\rowcolor{DCPNshade}
\cellcolor{white} & DCPN (ours) & \textbf{12.76} & \textbf{17.28} & \textbf{13.21} & \textbf{9.790} & \textbf{13.26} & \textbf{10.57} & \textbf{14.98} & \textbf{11.97} & \textbf{8.726} & \textbf{11.56} \\
\addlinespace[3pt]
6 & DMPC & 17.33 & 26.10 & 18.85 & 13.07 & 18.84 & 7.554 & 10.67 & 8.759 & 6.726 & 8.427 \\
\rowcolor{DCPNshade}
\cellcolor{white} & DCPN (ours) & \textbf{6.426} & \textbf{8.266} & \textbf{6.775} & \textbf{5.477} & \textbf{6.736} & \textbf{6.983} & \textbf{9.536} & \textbf{8.080} & \textbf{6.275} & \textbf{7.719} \\
\addlinespace[3pt]
7 & DMPC & 8.274 & 11.98 & 9.346 & 7.221 & 9.205 & 6.778 & 9.298 & 7.867 & 6.172 & 7.529 \\
\rowcolor{DCPNshade}
\cellcolor{white} & DCPN (ours) & \textbf{5.683} & \textbf{7.043} & \textbf{5.916} & \textbf{5.002} & \textbf{5.911} & \textbf{6.498} & \textbf{8.829} & \textbf{7.554} & \textbf{5.923} & \textbf{7.201} \\
\addlinespace[3pt]
8 & DMPC & 6.108 & 8.002 & 6.601 & 5.429 & 6.535 & 6.298 & 8.484 & 7.294 & 5.805 & 6.970 \\
\rowcolor{DCPNshade}
\cellcolor{white} & DCPN (ours) & \textbf{5.515} & \textbf{6.818} & \textbf{5.747} & \textbf{4.881} & \textbf{5.740} & \textbf{6.225} & \textbf{8.395} & \textbf{7.231} & \textbf{5.785} & \textbf{6.909} \\
\midrule
\multicolumn{12}{@{}l}{\small\itshape Higher-timestep and ANN references} \\[2pt]
9 & DMPC & 5.661 & 6.965 & 5.871 & 4.971 & 5.867 & 6.233 & 8.393 & 7.226 & 5.738 & 6.898 \\
10 & DMPC & 5.502 & 6.779 & 5.721 & 4.859 & 5.715 & 6.182 & 8.327 & 7.176 & 5.705 & 6.848 \\
-- & ANN & 5.472 & 6.704 & 5.653 & 4.819 & 5.662 & 6.135 & 8.257 & 7.112 & 5.664 & 6.792 \\
\bottomrule
\end{tabularx}
\par\smallskip
\begingroup\raggedright
\small
WT-2: WikiText-2; RP: RedPajama.
\par\endgroup
\end{table}

\begin{table}[htbp]
\centering
\caption{LLaMA accuracy (\%, $\uparrow$) by task and timestep. Mean averages the four task scores.}
\label{tab:2}
\small
\setlength{\tabcolsep}{2pt}
\renewcommand{\arraystretch}{1.13}
\begin{tabularx}{\linewidth}{cl*{10}{>{\columncolor{white}[\dimexpr\tabcolsep+1pt\relax][\tabcolsep]\centering\arraybackslash}X}}
\toprule
& & \multicolumn{5}{c}{\textbf{LLaMA-2-7B}} & \multicolumn{5}{c}{\textbf{LLaMA-3-8B}} \\
\cmidrule(lr){3-7}\cmidrule(l){8-12}
$T$ & Method & \multicolumn{1}{c}{ARC-C} & \multicolumn{1}{c}{ARC-E} & \multicolumn{1}{c}{PIQA} & \multicolumn{1}{c}{WG} & \multicolumn{1}{c}{Mean} & \multicolumn{1}{c}{ARC-C} & \multicolumn{1}{c}{ARC-E} & \multicolumn{1}{c}{PIQA} & \multicolumn{1}{c}{WG} & \multicolumn{1}{c}{Mean} \\
\midrule
5 & DMPC & 40.36 & 67.68 & 74.05 & 62.19 & 61.07 & 27.73 & 44.40 & 63.06 & 57.38 & 48.14 \\
\rowcolor{DCPNshade}
\cellcolor{white} & DCPN (ours) & \textbf{42.06} & \textbf{68.98} & \textbf{75.52} & \textbf{66.14} & \textbf{63.18} & \textbf{39.51} & \textbf{61.62} & \textbf{71.16} & \textbf{65.59} & \textbf{59.47} \\
\addlinespace[3pt]
6 & DMPC & 42.06 & 71.25 & 77.04 & 66.30 & 64.16 & 50.17 & \textbf{76.68} & 79.27 & 71.03 & 69.29 \\
\rowcolor{DCPNshade}
\cellcolor{white} & DCPN (ours) & \textbf{44.37} & \textbf{73.11} & \textbf{77.97} & \textbf{66.77} & \textbf{65.56} & \textbf{51.11} & 76.64 & \textbf{79.92} & \textbf{71.11} & \textbf{69.70} \\
\addlinespace[3pt]
7 & DMPC & 43.43 & 72.56 & \textbf{78.51} & 67.96 & 65.62 & \textbf{51.96} & 77.10 & 80.09 & 72.30 & 70.36 \\
\rowcolor{DCPNshade}
\cellcolor{white} & DCPN (ours) & \textbf{45.65} & \textbf{74.41} & 78.24 & \textbf{68.90} & \textbf{66.80} & 51.71 & \textbf{77.19} & \textbf{80.69} & \textbf{72.61} & \textbf{70.55} \\
\addlinespace[3pt]
8 & DMPC & 46.25 & 73.61 & \textbf{78.35} & 69.77 & 67.00 & \textbf{54.10} & 77.57 & 81.01 & 73.01 & 71.42 \\
\rowcolor{DCPNshade}
\cellcolor{white} & DCPN (ours) & \textbf{46.59} & \textbf{73.99} & \textbf{78.35} & \textbf{70.17} & \textbf{67.28} & 53.92 & \textbf{77.95} & \textbf{81.07} & \textbf{73.48} & \textbf{71.61} \\
\midrule
\multicolumn{12}{@{}l}{\small\itshape Higher-timestep and ANN references} \\[2pt]
9 & DMPC & 46.59 & 73.95 & 78.24 & 69.93 & 67.18 & 53.92 & 77.31 & 80.74 & 72.38 & 71.09 \\
10 & DMPC & 46.08 & 73.95 & 78.24 & 70.09 & 67.09 & 53.75 & 77.53 & 80.63 & 73.56 & 71.37 \\
-- & ANN & 46.42 & 74.62 & 79.11 & 69.06 & 67.30 & 53.50 & 77.69 & 80.79 & 72.69 & 71.17 \\
\bottomrule
\end{tabularx}
\par\smallskip
\begingroup\raggedright
\small
WG: WinoGrande.
\par\endgroup
\end{table}

\FloatBarrier
\label{app:conventional-discussion}
Across all four LLaMA timesteps, DCPN lowers PPL on every corpus and improves mean accuracy. Individual tasks can still regress. For example, at $T=8$, LLaMA-3 ARC-C accuracy falls from 54.10 to 53.92.

\begin{table}[htbp]
\centering
\caption{Public-method WikiText-2 PPL ($\downarrow$). Methods retain their listed budgets.}
\label{tab:public-method-ppl}
\small\setlength{\tabcolsep}{5pt}\renewcommand{\arraystretch}{1.05}
\begin{tabular}{lccc}
\toprule
Method & Setting & LLaMA-2-7B & LLaMA-3-8B \\
\midrule
ANN & -- & 5.472 & 6.135 \\
DMPC & $T=8$ & 6.108 & 6.298 \\
SpikeLLM & $T=2$, W4A4 & 11.60 & 17.84 \\
LAS & $T=16$ & 5.971 & 7.450 \\
FAS & $T=16$ & 8.766 & 9.231 \\
SpikedAttention & $T=40$ & 5.974 & 6.637 \\
\rowcolor{DCPNshade}
DCPN (ours) & $T=8$ & \textbf{5.515} & \textbf{6.225} \\
\bottomrule
\end{tabular}
\end{table}

\section{Mechanism and Response Diagnostics}
\label{app:diagnostics}

\subsection{Bottleneck Localization and Figure 1 Diagnostics}
\label{app:localization}
\paragraph{Retained quality.} Figure~\ref{fig:problem-diagnosis}(b) reports LLaMA-2-7B DMPC quality as a percentage of ANN quality. We use $100\,\mathrm{PPL}_{\mathrm{ANN}}/\mathrm{PPL}_{\mathrm{DMPC}}$ for WikiText-2 and $100\,s_{\mathrm{DMPC}}/s_{\mathrm{ANN}}$ for each score $s$ (mean four-task accuracy or 4K RULER).

\label{app:diagnostic-protocol}

\paragraph{Component interventions.}
Figure~\ref{fig:problem-diagnosis}(d--f) uses released DMPC at $T=8$, $G=2$ with no additional spike cap. We perform the component interventions in panel (d) only on LLaMA-2-7B. We substitute $T'=10$ DMPC response parameters for one family at a time (post-Softmax, full attention, Q, K, Q+K, V or MLP), holding all others fixed. At 512, 1K, 2K and 4K, all arms share 670, 334, 166 and 83 non-overlapping WikiText-2 test windows, respectively. Recovery is baseline minus intervention NLL.

At 4K, replacing only the post-Softmax response reduces NLL by 0.5013, close to the 0.4870 reduction from replacing the full attention block. This comparison isolates one recoverable source of error in the LLaMA-2-7B DMPC baseline.

\paragraph{Probability mass and reconstruction error.}
Panel (e) measures $100\,\mathbb{E}_{a}[\mathcal M_{\mathrm{erase}}(a;\phi)]$, using the erased-mass definition in Eq.~\ref{eq:erased-mass}. Its LLaMA-2 series uses 64 sampled attention rows per layer on 564, 281, 140, and 70 windows at 512--4K; the LLaMA-3 series uses four deterministic rows per layer on 565, 282, 141, 70, and 35 windows at 512--8K. The corresponding percentages are 4.984, 7.998, 12.033, and 17.920 for LLaMA-2, and 7.565, 11.416, 15.269, 19.056, and 25.091 for LLaMA-3.

Panel (f) uses full-window passes and 64 sampled rows in each of the 32 layers for both models. It uses 564/281/140/70 windows for LLaMA-2 and 476/238/119/59/29 for LLaMA-3 at the lengths shown. These fixed windows come from the final 10\% of the WikiText-2 training token stream, a partition held out from activation fitting but overlapping the model-selection partition. They serve here as fixed-checkpoint diagnostic inputs. Within each model and length, both metrics use identical inputs and sampled positions along the original DMPC trajectory. Let $A_i$ be the pre-encoding Softmax probabilities, $\hat A_i$ their reconstructed responses, and $V_i$ the corresponding values at the same site. For each layer we report
\begin{equation}
\mathrm{A\ NMSE}=\frac{\sum_i\|\hat A_i-A_i\|_F^2}{\sum_i\|A_i\|_F^2},\qquad
\mathrm{AV\ NMSE}=\frac{\sum_i\|(\hat A_i-A_i)V_i\|_F^2}{\sum_i\|A_iV_i\|_F^2}.
\label{eq:fig1-probability-output-nmse}
\end{equation}
We pool squared sums over windows, heads and sampled rows before division. All four heatmaps share a logarithmic scale from $5\times10^{-5}$ to $1$. Axis labels 0 and 32 bound the 32 layers.

Pooling over layers, A NMSE and $AV$ NMSE grow by $2.89\times$ and $6.27\times$ from 512 to 4K on LLaMA-2 and by $2.53\times$ and $10.56\times$ from 512 to 8K on LLaMA-3. Output error grows faster in relative terms. Different reference energies preclude interpreting the ratio of absolute NMSE values as an amplification factor.

The streamed LLaMA-3 diagnostic in Table~\ref{tab:llama3-band-length} uses the same four deterministic rows per layer and window as panel (e).

\begin{table}[htbp]
\centering
\caption{Streamed post-Softmax errors on WikiText-2 for LLaMA-3-8B DMPC at $T=8$ ($\downarrow$). Lost mass counts positive input probability mass mapped to zero.}
\label{tab:llama3-band-length}
\small
\setlength{\tabcolsep}{4pt}
\renewcommand{\arraystretch}{1.05}
\begin{tabular}{ccccc}
\toprule
Length & Windows & Lost mass (\%) & Row-mass error & AV NMSE ($\times10^{-3}$) \\
\midrule
1K & 282 & 11.42 & 0.0868 & 18.4 \\
2K & 141 & 15.27 & 0.1239 & 36.2 \\
4K & 70  & 19.06 & 0.1597 & 53.2 \\
8K & 35  & 25.09 & 0.2175 & 76.0 \\
\bottomrule
\end{tabular}
\end{table}

\FloatBarrier
\subsection{Paired Response Repair across Four Models}
\label{app:cross-model-diagnostics}
\label{app:paired-response-diagnostics}
DMPC and DCPN use $T=8$, $G=2$, and no additional output-spike cap. We use the same eight held-out source-text starting positions across models, with model-specific tokenization. Context length is the total token count including the static prefix. Within each model and length, both mappings receive identical ANN attention probabilities $A$ and corresponding values $V$, isolating response encoding on common tensors rather than differences between evolving hidden states.

\begin{table}[H]
\centering
\caption{Paired response diagnostics at $T=8$ on common ANN attention/value tensors. Lower values are better for all three metrics.}
\label{tab:paired-response-four-model}
\small\setlength{\tabcolsep}{5pt}\renewcommand{\arraystretch}{1.05}
\begin{tabular}{lc cH cH cH}
\toprule
& & \multicolumn{2}{c}{Lost mass (\%)} & \multicolumn{2}{c}{Zero-response (\%)} & \multicolumn{2}{c}{AV NMSE ($\times10^{-3}$)} \\
\cmidrule(lr){3-4}\cmidrule(lr){5-6}\cmidrule(lr){7-8}
Model & Length & DMPC & DCPN & DMPC & DCPN & DMPC & DCPN \\
\midrule
LLaMA-2-7B & 1K & 9.55 & \textbf{5.93} & 96.28 & \textbf{91.83} & 13.59 & \textbf{10.23} \\
 & 2K & 12.19 & \textbf{8.32} & 98.24 & \textbf{95.67} & 19.47 & \textbf{14.41} \\
 & 4K & 14.45 & \textbf{11.27} & 99.13 & \textbf{98.04} & 25.12 & \textbf{18.50} \\
\midrule
LLaMA-3-8B & 1K & 9.05 & \textbf{6.25} & 96.27 & \textbf{92.71} & 10.27 & \textbf{4.349} \\
 & 2K & 11.54 & \textbf{8.46} & 98.15 & \textbf{96.16} & 17.80 & \textbf{7.452} \\
 & 4K & 13.21 & \textbf{10.05} & 99.08 & \textbf{98.05} & 23.21 & \textbf{10.38} \\
 & 8K & 14.06 & \textbf{11.03} & 99.55 & \textbf{99.06} & 27.38 & \textbf{12.57} \\
\midrule
Qwen2.5-7B & 1K & 12.37 & \textbf{9.20} & 95.54 & \textbf{91.92} & 9.435 & \textbf{3.357} \\
 & 2K & 16.81 & \textbf{12.81} & 97.74 & \textbf{95.40} & 17.97 & \textbf{5.055} \\
 & 4K & 19.54 & \textbf{15.56} & 98.94 & \textbf{97.76} & 25.23 & \textbf{6.929} \\
 & 8K & 21.15 & \textbf{17.36} & 99.50 & \textbf{98.93} & 27.90 & \textbf{7.945} \\
 & 16K & 23.79 & \textbf{19.87} & 99.75 & \textbf{99.46} & 35.43 & \textbf{10.07} \\
\midrule
Qwen3-8B & 1K & 10.26 & \textbf{7.51} & 96.07 & \textbf{92.92} & 15.90 & \textbf{4.273} \\
 & 2K & 13.37 & \textbf{10.14} & 97.99 & \textbf{96.10} & 27.39 & \textbf{5.451} \\
 & 4K & 15.82 & \textbf{12.45} & 98.99 & \textbf{97.99} & 36.64 & \textbf{6.709} \\
 & 8K & 16.92 & \textbf{13.61} & 99.49 & \textbf{99.00} & 38.68 & \textbf{8.605} \\
 & 16K & 18.30 & \textbf{15.00} & 99.74 & \textbf{99.49} & 47.65 & \textbf{10.70} \\
\bottomrule
\end{tabular}
\end{table}

We report erased mass (Eq.~\ref{eq:erased-mass}) as a mean percentage per row. The zero-response ratio counts the fraction of positive entries mapped to zero, excluding masked positions. In Eq.~\ref{eq:fig1-probability-output-nmse} we now set $\hat A_i=F_\phi(A_i)$ on the same ANN inputs for both methods, whereas Figure~\ref{fig:problem-diagnosis}(f) follows the original DMPC trajectory.

At 16K the reduction in erased mass is 3.92 percentage points for Qwen2.5 and 3.30 for Qwen3. The decoded row sum can still differ from one.

\subsection{Response-Construction Diagnostics}
\label{app:weak-mass-length}

We evaluate the DMPC, weak-response, coverage, and Dual-endpoint responses from the LLaMA-2-7B $T=6$ construction setting on 1,055 non-overlapping held-out windows: 564, 281, 140, and 70 windows at lengths 512, 1K, 2K, and 4K, respectively. Every window covers all 32 layers with 64 sampled attention rows per layer. We measure lost mass and $AV$ NMSE as in Appendix~\ref{app:cross-model-diagnostics}. Row-mass error measures how far the reconstructed row sum deviates from one.

From 512 to 4K, DMPC loses an increasing share of attention mass, and its $AV$ NMSE rises from 0.0739 to 0.3599 (Table~\ref{tab:weak-mass-full}).

\begin{table}[htbp]
\centering
\caption{Response construction on LLaMA-2-7B at $T=6$. Bold marks the lowest error at each length.}
\label{tab:weak-mass-full}
\small
\setlength{\tabcolsep}{7pt}
\renewcommand{\arraystretch}{1.05}
\begin{tabular}{clccc}
\toprule
Length & Response & Lost mass (\%) & Row-mass error & AV NMSE ($\times10^{-3}$) \\
\midrule
512
 & DMPC      & 16.347 & 0.1433 & 73.9 \\
 & Weak-response &  6.553 & 0.0480 & 19.6 \\
 & Coverage      & 11.425 & 0.0995 & 52.0 \\
\rowcolor{DCPNshade}
\cellcolor{white} & \textbf{Dual-endpoint} & \textbf{6.531} & \textbf{0.0369} & \textbf{16.3} \\
\addlinespace[2pt]
1K
 & DMPC      & 23.746 & 0.2150 & 123.0 \\
 & Weak-response & 11.445 & 0.0649 & 25.2 \\
 & Coverage      & 17.961 & 0.1597 & 79.9 \\
\rowcolor{DCPNshade}
\cellcolor{white} & \textbf{Dual-endpoint} & \textbf{11.414} & \textbf{0.0548} & \textbf{21.1} \\
\addlinespace[2pt]
2K
 & DMPC      & 33.800 & 0.3122 & 221.8 \\
 & Weak-response & 18.376 & 0.0978 & 36.9 \\
 & Coverage      & 26.886 & 0.2433 & 140.5 \\
\rowcolor{DCPNshade}
\cellcolor{white} & \textbf{Dual-endpoint} & \textbf{18.341} & \textbf{0.0896} & \textbf{32.4} \\
\addlinespace[2pt]
4K
 & DMPC      & 47.521 & 0.4499 & 359.9 \\
 & Weak-response & 29.028 & 0.1537 & 59.4 \\
 & Coverage      & 40.194 & 0.3728 & 240.6 \\
\rowcolor{DCPNshade}
\cellcolor{white} & \textbf{Dual-endpoint} & \textbf{28.989} & \textbf{0.1497} & \textbf{56.1} \\
\bottomrule
\end{tabular}
\end{table}

Across all four lengths, adding complementary coverage repair reduces erased mass by less than 0.04 percentage points beyond weak-response repair alone. Row-mass error and $AV$ NMSE decrease at every length.

\section{Ablation and Calibration Sensitivity}
\label{app:calibration}

\subsection{Endpoint Ablation by Task Group}
\label{app:endpoint-ablation}
For LLaMA-2, PPL in Table~\ref{tab:3} uses all 166 WikiText-2 test windows (339,802 predicted tokens). On the eight 2K holdout windows in Appendix~\ref{app:matched-protocol}, $AV$ NMSE is 0.0206 for both DMPC and General search, 0.0192 for Coverage-only, 0.0045 for Weak-only and 0.0044 for Dual-endpoint. The LLaMA-2 Dual-endpoint results use the forward-confirmed $T=8$ checkpoint.

On LLaMA-3-8B, the benefit of adding coverage repair grows
with context length (Table~\ref{tab:llama3-endpoint}).
Dual-endpoint trails Weak-only by 0.89 percentage points at
1K but leads by 3.18, 8.34, and 19.78 points at 2K, 4K,
and 8K, respectively.

\begin{table}[H]
\centering
\caption{Response construction on LLaMA-3-8B at $T=8$.
We report WikiText-2 PPL and NeedleBench scores.
The mean equally weights the four context lengths.}
\label{tab:llama3-endpoint}
\small
\setlength{\tabcolsep}{7pt}
\renewcommand{\arraystretch}{1.05}
\begin{tabular}{lcccccc}
\toprule
 & & \multicolumn{5}{c}{NeedleBench (\%, $\uparrow$)} \\
\cmidrule(l){3-7}
Construction & PPL $\downarrow$ & 1K & 2K & 4K & 8K & Mean \\
\midrule
Weak-only & 6.247 & \textbf{96.06} & 87.05 & 78.48 & 40.03 & 75.41 \\
\rowcolor{DCPNshade}
Dual-endpoint & \textbf{6.225} & 95.17 & \textbf{90.23}
& \textbf{86.82} & \textbf{59.81} & \textbf{83.01} \\
\bottomrule
\end{tabular}
\end{table}

\begin{table}[H]
\centering
\caption{NeedleBench scores (\%) by task group. $\Delta$ is the difference in percentage points between Dual-endpoint and Weak-only, computed before rounding. Each group contributes one third of the macro average.}
\label{tab:endpoint-task-scores}
\small
\setlength{\tabcolsep}{7pt}
\renewcommand{\arraystretch}{1.05}
\begin{tabular}{lclcHcc}
\toprule
Model & Length & Task group & $n$ & Dual-endpoint & Weak-only & $\Delta$ \\
\midrule
LLaMA-2 & 4K & Single retrieval & 110 & 60.91 & 62.73 & $-1.82$ \\
 & & Multi retrieval & 10 & 57.27 & 32.73 & $+24.55$ \\
 & & Multi reasoning & 88 & 55.40 & 55.40 & 0.00 \\
 & & Macro average & 208 & 57.86 & 50.28 & $+7.58$ \\
\midrule
LLaMA-3 & 4K & Single retrieval & 110 & 80.91 & 58.18 & $+22.73$ \\
 & & Multi retrieval & 10 & 95.45 & 95.45 & 0.00 \\
 & & Multi reasoning & 88 & 84.09 & 81.82 & $+2.27$ \\
 & & Macro average & 208 & 86.82 & 78.48 & $+8.34$ \\
\midrule
LLaMA-3 & 8K & Single retrieval & 110 & 43.64 & 19.09 & $+24.55$ \\
 & & Multi retrieval & 10 & 68.18 & 44.55 & $+23.64$ \\
 & & Multi reasoning & 88 & 67.61 & 56.44 & $+11.17$ \\
 & & Macro average & 208 & 59.81 & 40.03 & $+19.78$ \\
\bottomrule
\end{tabular}
\end{table}

On LLaMA-2 at 4K, Dual-endpoint gains 24.55 points over Weak-only on multi-retrieval, loses 1.82 on single retrieval and ties on multi-reasoning (Table~\ref{tab:endpoint-task-scores}). Multi-retrieval contributes one third of the macro score despite having just ten cases. On LLaMA-3, single retrieval accounts for most of the 4K gain. All three groups improve at 8K.

\subsection{Repair-Phase Placement}
\label{app:phase-placement-details}
Table~\ref{tab:phase-task-scores} breaks down the NeedleBench scores in Table~\ref{tab:phase-position-ablation} by task group. Tail reuses the main LLaMA-2-7B $T=8$ DCPN checkpoint. We compute differences before rounding.

For Front, Middle and Tail, WikiText-2 PPL is 5.523, 5.521 and 5.515, respectively. Local $AV$ NMSE during selection is 0.0131, 0.0145 and 0.0124, distinct from the held-out measure in Appendix~\ref{app:endpoint-ablation}.
\begin{table}[H]
\centering
\caption{NeedleBench phase-placement task-group scores (\%) on LLaMA-2-7B at $T=8$. Each group has the same case count at every length.}
\label{tab:phase-task-scores}
\small
\setlength{\tabcolsep}{5pt}
\renewcommand{\arraystretch}{1.05}
\begin{tabular}{clcccc}
\toprule
Length & Phase & Single retrieval & Multi retrieval & Multi reasoning & Macro average \\
\midrule
1K & Front & 93.64 & 98.18 & 61.08 & 84.30 \\
 & Middle & 95.45 & 98.18 & 58.81 & 84.15 \\
\rowcolor{DCPNshade}
\cellcolor{white} & Tail & 91.82 & 95.45 & 75.28 & 87.52 \\
\midrule
2K & Front & 88.18 & 81.82 & 69.60 & 79.87 \\
 & Middle & 86.36 & 81.82 & 69.60 & 79.26 \\
\rowcolor{DCPNshade}
\cellcolor{white} & Tail & 89.09 & 90.91 & 66.19 & 82.06 \\
\midrule
4K & Front & 53.64 & 52.73 & 57.67 & 54.68 \\
 & Middle & 50.91 & 50.91 & 57.95 & 53.26 \\
\rowcolor{DCPNshade}
\cellcolor{white} & Tail & 60.91 & 57.27 & 55.40 & 57.86 \\
\bottomrule
\end{tabular}
\end{table}
At 1K, Tail makes up for lower retrieval scores with higher multi-reasoning accuracy. At 2K, multi-retrieval contributes the largest gain.
\FloatBarrier
\subsection{AV versus MSE Screening}
\label{app:av-mse-complete}
Tables~\ref{tab:av-mse-main} and~\ref{tab:av-mse-llama3} compare
$AV$ and activation MSE screening on LLaMA-2-7B and LLaMA-3-8B,
respectively. For each model, both runs start from the same
checkpoint and share the candidate rules, layer order, shortlist
quotas, acceptance rule, and confirmation budget. Each run
collects activations from its own updated model. The $AV$ rows
report the main DCPN checkpoints.

Across the two passes, $AV$ and MSE screening lead to 399 and
404 full-model evaluations of non-current candidates on LLaMA-2,
respectively, and 402 and 396 on LLaMA-3. At 4K, $AV$ improves
NeedleBench by 4.73 points on LLaMA-2 and 3.79 on LLaMA-3.
On LLaMA-3, the largest gain occurs at 8K, where the score
rises from 41.96 to 59.81 (+17.85 points). On RULER, MSE
performs slightly better at 1K, while $AV$ leads at 2K, 4K,
and 8K.

\begingroup
\setlength{\intextsep}{6pt}
\setlength{\abovecaptionskip}{4pt}
\begin{table}[H]
\centering
\caption{$AV$ versus activation MSE screening on LLaMA-3-8B at
$T=8$. Both objectives use Dual-endpoint responses and two
forward confirmation passes. PPL is measured on WikiText-2.
Means equally weight the tested lengths. Bold indicates the
better score.}
\label{tab:av-mse-llama3}
\small
\setlength{\tabcolsep}{3pt}
\renewcommand{\arraystretch}{1.05}
\begin{tabular}{lcG{10pt}ccccG{10pt}cccc}
\toprule
 & & \multicolumn{5}{c}{NeedleBench (\%, $\uparrow$)}
 & \multicolumn{5}{c}{RULER (\%, $\uparrow$)} \\
\cmidrule(lr){3-7}\cmidrule(l){8-12}
Objective & PPL $\downarrow$
& 1K & 2K & 4K & 8K & Mean
& 1K & 2K & 4K & 8K & Mean \\
\midrule
\rowcolor{DCPNshade}
AV
& \textbf{6.225}
& \textbf{95.17} & \textbf{90.23}
& \textbf{86.82} & \textbf{59.81} & \textbf{83.01}
& 94.46 & \textbf{93.22}
& \textbf{89.40} & \textbf{61.35} & \textbf{84.61} \\
MSE
& 6.254
& 94.17 & 84.39 & 83.03 & 41.96 & 75.89
& \textbf{95.12} & 86.43 & 83.84 & 57.87 & 80.82 \\
\bottomrule
\end{tabular}
\end{table}
\endgroup

\FloatBarrier
\subsection{Model-Level Confirmation}
\label{sec:model-confirmation}

Independent confirmation lowers PPL and improves retrieval over local selection at every length (Table~\ref{tab:confirmation-schedule}). Reverse sequential updates gain 3.97 points at 4K but lose 1.27 at 2K relative to local selection. Forward confirmation leads on all metrics, raising mean NeedleBench from 39.02 to 45.13 and lowering test PPL from 6.575 to 6.426. In forward order, the inputs used to select each response already reflect updates to preceding layers. Appendix~\ref{app:candidate-ranking} examines candidate rankings.

\begingroup
\setlength{\intextsep}{6pt}
\begin{table}[H]
\centering
\caption{Confirmation on LLaMA-2-7B at $T=6$. We report WikiText-2 PPL and NeedleBench scores on 624 cases, 208 per length. Task groups and lengths each receive equal weight.}
\label{tab:confirmation-schedule}
\small
\setlength{\tabcolsep}{4pt}
\renewcommand{\arraystretch}{1.05}
\begin{tabular}{lccG{12pt}ccc}
\toprule
& \multicolumn{2}{c}{PPL $\downarrow$} & \multicolumn{4}{c}{NeedleBench (\%, $\uparrow$)} \\
\cmidrule(lr){2-3}\cmidrule(l){4-7}
Selection schedule & Validation & Test & 1K & 2K & 4K & Mean \\
\midrule
Local only & 7.508 & 6.575 & 67.75 & 46.06 & 3.24 & 39.02 \\
Independent & 7.439 & 6.531 & 70.22 & 48.39 & 3.79 & 40.80 \\
Reverse sequential & 7.459 & 6.560 & 68.91 & 44.79 & 7.21 & 40.30 \\
\rowcolor{DCPNshade}
Forward sequential & \textbf{7.288} & \textbf{6.426} & \textbf{71.25} & \textbf{55.53} & \textbf{8.62} & \textbf{45.13} \\
\bottomrule
\end{tabular}
\end{table}
\endgroup

\subsection{Controlled Candidate-Selection Diagnostics}
\label{app:controlled-selection}
We separate three questions. The fixed-state factorial experiment isolates response construction under each local objective (Table~\ref{tab:4}). The matched experiment tests confirmation along a matched layerwise selection trajectory (Table~\ref{tab:r3-deployment}). In the full procedure, each screening objective leads to its own sequence of updates over two passes (Table~\ref{tab:av-mse-main}). These protocols use different checkpoints.

\subsubsection{Candidate Ranking and Shortlist Quality}
\label{app:candidate-ranking}
\label{sec:candidate-ranking-ablation}

To assess how reliably local objectives order candidates by model quality, we compare elementwise and attention--value reconstruction:

\begin{equation}
\begin{aligned}
\mathcal L_{\mathrm{MSE}}(\phi)
&=\mathbb E\|F_\phi(A)-A\|_F^2,\\
\mathcal L_{\mathrm{AV}}(\phi)
&=\mathbb E\|(F_\phi(A)-A)V\|_F^2.
\end{aligned}
\end{equation}

We score every candidate with both local proxies and measure its validation NLL in the same surrounding model. Spearman's $\rho$ measures the rank correlation between each proxy and validation NLL. R@2 is the fraction of layers where the two candidates with the lowest local scores include the model's best candidate. Regret is the excess validation NLL over that candidate. Local selection uses the proxy's top choice. Confirmation evaluates both shortlisted candidates in the deployed model and keeps the one with lower validation NLL.

Table~\ref{tab:r3-ranking} shows only moderate local-to-model rank association at $T=8$. For Dual-endpoint/AV, Spearman correlation is $\rho=0.356$ and R@2 is $0.125$. Confirming the two locally shortlisted candidates lowers mean validation-NLL regret from $0.00639$ to $0.00375$, although the shortlist often excludes the model-best response.

\begin{table}[htbp]
\centering
\caption{Candidate ranking on held-out LLaMA-2-7B layers at $T=8$. Higher $\rho$ and R@2 indicate better rankings. Lower validation-NLL regret is better.}
\label{tab:r3-ranking}
\small
\setlength{\tabcolsep}{8pt}
\renewcommand{\arraystretch}{1.05}
\begin{tabular}{lccccc}
\toprule
 & & & & \multicolumn{2}{c}{NLL regret ($\times10^{-3}$)} \\
\cmidrule(lr){5-6}
Family & Proxy & $\rho$ & R@2 & Local & Confirmed \\
\midrule
Dual-endpoint & AV & 0.356 & 0.125 & 6.39 & 3.75 \\
Dual-endpoint & MSE & 0.312 & 0.031 & 3.46 & 2.84 \\
Fixed & AV & 0.483 & 0.094 & 5.23 & 4.22 \\
Fixed & MSE & 0.416 & 0.094 & 6.69 & 6.48 \\
\bottomrule
\end{tabular}
\end{table}

\FloatBarrier

\subsubsection{Response Construction across Local Objectives}
\label{app:factorial-ablation}
We use the controlled LLaMA-2-7B settings in Table~\ref{tab:experiment-configuration}. Both families share the initial trajectory, FS dynamics, phase assignment and eight scalars per site. Only the post-Softmax parameters vary. Each layer uses the response selected by its local objective.

\label{sec:response-objective-ablation}
We cross fixed and Dual-endpoint responses with MSE and $AV$ screening. Each cell evaluates 45 candidates. The fixed family varies 45 scales, while Dual-endpoint crosses 15 scales with three tail factors. Both include the original 15 fixed responses. This comparison precedes sequential confirmation.

\begin{table}[!htb]
\centering
\caption{Response construction $\times$ calibration objective. WikiText-2 perplexity ($\downarrow$) on LLaMA-2-7B at $T=8$; bold marks the lower value in each column.}
\label{tab:4}
\small
\setlength{\tabcolsep}{5pt}
\renewcommand{\arraystretch}{1.18}
\begin{tabular}{lcc}
\toprule
Response & MSE & AV \\
\midrule
Fixed & 5.829 & 5.902 \\
\rowcolor{DCPNshade}
Dual-endpoint & \textbf{5.607} & \textbf{5.688} \\
\bottomrule
\end{tabular}
\end{table}

Dual-endpoint reduces PPL by 3.81\% under MSE and 3.62\% under $AV$ (Table~\ref{tab:4}). The corresponding NLL differences are $-0.038804$ and $-0.036868$. MSE yields lower PPL than $AV$ for both families. Under MSE, Dual-endpoint has slightly higher local activation NMSE than the fixed response (0.001042 versus 0.001022) but lower test PPL (5.607 versus 5.829).

On the original 15-scale MSE grid, the reference PPL is 5.789, compared with 5.607 for Dual-endpoint at $T=8$.

\subsubsection{Matched Model-Level Confirmation}
\label{app:matched-confirmation}
\begin{table}[!htb]
\centering
\caption{Matched model-level confirmation on LLaMA-2-7B at $T=8$. We use equal full-model evaluation budgets within each comparison and select on validation NLL. Bold marks lower PPL on the full WikiText-2 test set.}
\label{tab:r3-deployment}
\small
\setlength{\tabcolsep}{4pt}
\renewcommand{\arraystretch}{1.05}
\begin{tabular}{lccc}
\toprule
Family & Proxy & Local only & Model confirmed \\
\midrule
Dual-endpoint & AV & 5.652 & \textbf{5.633} \\
Dual-endpoint & MSE & \textbf{5.615} & 5.617 \\
Fixed & AV & 5.784 & \textbf{5.754} \\
Fixed & MSE & 5.819 & \textbf{5.787} \\
\bottomrule
\end{tabular}
\end{table}

Confirmation reduces test PPL in three of four settings (Table~\ref{tab:r3-deployment}). For Dual-endpoint/$AV$, PPL falls from 5.652 to 5.633, a 0.35\% reduction before rounding. For Dual-endpoint/MSE, it rises from 5.615 to 5.617 despite lower validation regret at shortlist size two. MSE yields lower PPL for Dual-endpoint and $AV$ for fixed responses, both before and after confirmation.

\subsection{Calibration-Length Transfer}
\label{sec:calibration-length-transfer}
On LLaMA-2-7B at $T=8$, 511-token calibration raises 4K NeedleBench from 4.89 (DMPC) to 54.29. The best 4K score, 58.43, comes from 2,044-token windows (Table~\ref{tab:calibration-length-transfer}).

All four calibration lengths improve retrieval at 2K and 4K, but only 511 and 1,022 tokens improve it at 1K. On this model, longer-context gains did not require calibration at the target length. PPL stays below DMPC and varies by at most 0.0160 across calibration lengths.

\begingroup
\setlength{\intextsep}{6pt}
\begin{table}[H]
\centering
\caption{Calibration-length transfer on LLaMA-2-7B at $T=8$. WikiText-2 PPL uses 16 test windows per length, so baselines differ from the full test. Bold marks the best DCPN values.}
\label{tab:calibration-length-transfer}
\small
\setlength{\tabcolsep}{5pt}
\renewcommand{\arraystretch}{1.12}
\begin{tabular}{cccccG{12pt}cc}
\toprule
& \multicolumn{4}{c}{PPL $\downarrow$} & \multicolumn{3}{c}{NeedleBench (\%, $\uparrow$)} \\
\cmidrule(lr){2-5}\cmidrule(l){6-8}
Calibration window & 512 & 1K & 2K & 4K & 1K & 2K & 4K \\
\midrule
DMPC (baseline) & 7.915 & 6.893 & 6.802 & 9.475 & 79.10 & 69.14 & 4.89 \\
511 & 7.839 & 6.717 & 6.151 & 6.030 & \textbf{81.62} & 80.51 & 54.29 \\
1,022 & 7.845 & 6.723 & 6.144 & 6.034 & 81.46 & \textbf{80.66} & 54.05 \\
2,044 & 7.850 & 6.723 & 6.151 & 6.030 & 77.54 & 80.55 & \textbf{58.43} \\
4,088 & \textbf{7.834} & \textbf{6.710} & \textbf{6.139} & \textbf{6.020} & 78.43 & 80.32 & 53.32 \\
\bottomrule
\end{tabular}
\end{table}
\endgroup

\subsection{Calibration-Data Sensitivity}
\label{app:calibration-data}
We vary the number of WikiText-2 calibration windows for two-grain Dual-endpoint $AV$ selection at $T=8$. On LLaMA-2-7B, we form four nested subsets of a 32-window sample. All four settings update all 32 layers. We fix the eight disjoint selection windows, reference model, candidate pool and full 166-window test set across these subsets.

\begin{table}[!htb]
\centering
\caption{Calibration-data sensitivity on LLaMA-2-7B at $T=8$ using a fixed, nested split. Bold marks the lowest held-out $AV$ NMSE and WikiText-2 PPL at the displayed precision.}
\label{tab:calibration-size-sensitivity}
\small\setlength{\tabcolsep}{5pt}\renewcommand{\arraystretch}{1.05}
\begin{tabular}{ccc}
\toprule
Calibration windows & Held-out $AV$ NMSE $\downarrow$ & PPL $\downarrow$ \\
\midrule
4  & 0.00550 & \textbf{5.529} \\
8  & 0.00499 & 5.532 \\
16 & 0.00480 & \textbf{5.529} \\
32 & \textbf{0.00471} & 5.530 \\
\bottomrule
\end{tabular}
\end{table}

\FloatBarrier
With 4--32 nested calibration windows, held-out $AV$ NMSE declines while test PPL spans just 0.0025 (Table~\ref{tab:calibration-size-sensitivity}).

\section{Calibration Cost and Inference Energy}
\label{app:deployment-cost}

\subsection{Offline Calibration Cost}
\label{app:offline-cost}
For each configuration, we sum the number of NVIDIA L20 GPUs times the elapsed hours of each calibration job, excluding benchmark evaluation (Table~\ref{tab:offline-cost-total}). Calibration uses frozen pretrained weights and adds no search at inference.

\begin{table}[htbp]
\centering
\caption{Offline calibration on NVIDIA L20 GPUs. The upper rows give total GPU-hours by deployment timestep $T$ and reference timestep $T_{\mathrm{ref}}$. Dashes mark unreported settings. The lower rows break down the $T=8$ totals.}
\label{tab:offline-cost-total}
\small
\setlength{\tabcolsep}{6pt}
\renewcommand{\arraystretch}{1.05}
\begin{tabular}{cccccc}
\toprule
$T$ & $T_{\mathrm{ref}}$ & LLaMA-2-7B & LLaMA-3-8B & Qwen2.5-7B & Qwen3-8B \\
\midrule
5 & 7 & 19.74 & 21.63 & -- & -- \\
6 & 8 & 22.18 & 26.05 & -- & -- \\
7 & 9 & 25.28 & 29.02 & -- & -- \\
8 & 10 & 27.27 & 30.98 & 26.97 & 31.69 \\
\midrule
\multicolumn{2}{l}{Search (GPU-h)} & 24.03 & 25.36 & 22.98 & 27.47 \\
\multicolumn{2}{l}{Other (GPU-h)} & 3.24 & 5.62 & 3.99 & 4.22 \\
\multicolumn{2}{l}{Search share (\%)} & 88.1 & 81.9 & 85.2 & 86.7 \\
\bottomrule
\end{tabular}
\end{table}

Search includes candidate selection and model-level confirmation in both passes. Other GPU-hours cover reference construction, operator fitting and selection, and the remaining calibration steps.

\subsection{Spike Activity Measurement}
\label{app:spike-activity}
Table~\ref{tab:spike-activity-full} counts events at all 289 FS sites for the LLaMA-2-7B $T=8$ checkpoints and inputs in the NeedleBench ablation (Table~\ref{tab:3}). Other FS includes all sites outside post-Softmax. Independent rounding can shift component sums by 0.0001 billion. We report the original ratios. Dual-endpoint energy changes are $-0.035\%$, $-0.069\%$ and $+0.162\%$ at 1K, 2K and 4K, respectively.

\begingroup
\setlength{\intextsep}{6pt}
\setlength{\textfloatsep}{10pt}
\begin{table}[htbp]
\centering
\caption{FS events (billions) and theoretical energy on LLaMA-2-7B at $T=8$. The event ratio and percentage change in energy use DMPC at the same length as the reference.}
\label{tab:spike-activity-full}
\small
\setlength{\tabcolsep}{3.2pt}
\renewcommand{\arraystretch}{1.0}
\begin{tabular}{clccccccc}
\toprule
& & \multicolumn{5}{c}{FS spike activity} & \multicolumn{2}{c}{Theoretical energy} \\
\cmidrule(lr){3-7}\cmidrule(l){8-9}
Length & Method & \shortstack{Post-Softmax} & Other FS & All FS & \shortstack{Softmax share} & \shortstack{vs. DMPC} & J & $\Delta$ (\%) \\
\midrule
1K & DMPC & 0.0505 & 3.8139 & 3.8644 & 1.31\% & 1.0000$\times$ & 18.1531 & -- \\
   & Weak only & 0.0953 & 3.8196 & 3.9149 & 2.43\% & 1.0131$\times$ & 18.1609 & $+0.04$ \\
\rowcolor{DCPNshade}
\cellcolor{white}   & Dual-endpoint & 0.0955 & 3.8148 & 3.9103 & 2.44\% & 1.0119$\times$ & 18.1467 & $-0.04$ \\
\midrule
2K & DMPC & 0.1048 & 7.6532 & 7.7580 & 1.35\% & 1.0000$\times$ & 36.7229 & -- \\
   & Weak only & 0.2071 & 7.6589 & 7.8660 & 2.63\% & 1.0139$\times$ & 36.7144 & $-0.02$ \\
\rowcolor{DCPNshade}
\cellcolor{white}   & Dual-endpoint & 0.2075 & 7.6539 & 7.8615 & 2.64\% & 1.0133$\times$ & 36.6976 & $-0.07$ \\
\midrule
4K & DMPC & 0.2383 & 15.2894 & 15.5276 & 1.53\% & 1.0000$\times$ & 74.7585 & -- \\
   & Weak only & 0.4539 & 15.3898 & 15.8437 & 2.86\% & 1.0204$\times$ & 74.8960 & $+0.18$ \\
\rowcolor{DCPNshade}
\cellcolor{white}   & Dual-endpoint & 0.4548 & 15.3849 & 15.8398 & 2.87\% & 1.0201$\times$ & 74.8797 & $+0.16$ \\
\bottomrule
\end{tabular}
\end{table}
\endgroup

\FloatBarrier
\subsection{Theoretical Energy Estimation}
\label{app:energy}

We follow the MAC/AC operation-counting approach used by DMPC \citep{zheng2026}. A multiply--accumulate (MAC) operation multiplies an activation by a weight and adds the result to an accumulator; a spike-driven accumulate (AC) operation adds the corresponding weight when a spike arrives. The theoretical inference energy is
\begin{equation}
E_{\mathrm{total}}=E_{\mathrm{MAC}}N_{\mathrm{MAC}}+E_{\mathrm{AC}}N_{\mathrm{AC}},
\label{eq:energy-total}
\end{equation}
where $N_{\mathrm{MAC}}$ and $N_{\mathrm{AC}}$ count the respective operations over the evaluated inference sequence. We use the 45\,nm CMOS reference costs \citep{horowitz2014energy}
\begin{equation}
E_{\mathrm{MAC}}=4.6\,\mathrm{pJ},\qquad E_{\mathrm{AC}}=0.9\,\mathrm{pJ}.
\label{eq:energy-costs}
\end{equation}

\begin{table}[H]
\centering
\caption{Theoretical inference energy across deployment timesteps (J, $\downarrow$); parentheses give percentage reductions relative to the matching ANN baseline.}
\label{tab:energy-all-timesteps}
\small
\setlength{\tabcolsep}{1.6pt}
\renewcommand{\arraystretch}{1.12}
\begin{tabular}{clcccG{8pt}ccc}
\toprule
& & \multicolumn{3}{c}{\textbf{LLaMA-2-7B}} & \multicolumn{4}{c}{\textbf{LLaMA-3-8B}} \\
\cmidrule(lr){3-5}\cmidrule(l){6-9}
$T$ & Method & 1K & 2K & 4K & 1K & 2K & 4K & 8K \\
\midrule
5 & DMPC & 9.12\,(71.2) & 18.42\,(71.5) & 37.46\,(72.2) & 10.42\,(71.0) & 20.96\,(71.4) & 42.50\,(71.9) & 87.67\,(72.9) \\
\rowcolor{DCPNshade}
\cellcolor{white} & DCPN & 9.14\,(71.1) & 18.48\,(71.4) & 37.66\,(72.0) & 10.42\,(71.0) & 21.01\,(71.3) & 42.71\,(71.8) & 88.31\,(72.7) \\
6 & DMPC & 11.43\,(63.9) & 23.05\,(64.4) & 46.76\,(65.2) & 14.19\,(60.5) & 28.55\,(61.0) & 57.69\,(61.9) & 118.04\,(63.5) \\
\rowcolor{DCPNshade}
\cellcolor{white} & DCPN & 11.40\,(64.0) & 23.12\,(64.3) & 47.24\,(64.9) & 14.19\,(60.5) & 28.59\,(60.9) & 57.94\,(61.8) & 118.72\,(63.3) \\
7 & DMPC & 13.90\,(56.1) & 28.11\,(56.5) & 57.20\,(57.5) & 15.48\,(56.9) & 31.26\,(57.3) & 63.58\,(58.0) & 131.52\,(59.3) \\
\rowcolor{DCPNshade}
\cellcolor{white} & DCPN & 13.88\,(56.2) & 28.14\,(56.5) & 57.58\,(57.2) & 15.49\,(56.9) & 31.29\,(57.3) & 63.77\,(57.9) & 132.11\,(59.1) \\
8 & DMPC & 18.15\,(42.7) & 36.72\,(43.2) & 74.76\,(44.4) & 20.74\,(42.3) & 41.80\,(42.9) & 84.83\,(44.0) & 174.25\,(46.1) \\
\rowcolor{DCPNshade}
\cellcolor{white} & DCPN & 18.15\,(42.7) & 36.70\,(43.3) & 74.88\,(44.3) & 20.75\,(42.3) & 41.82\,(42.9) & 84.92\,(43.9) & 174.65\,(46.0) \\
\midrule
-- & ANN & 31.66\,(0.0) & 64.68\,(0.0) & 134.52\,(0.0) & 35.95\,(0.0) & 73.20\,(0.0) & 151.48\,(0.0) & 323.23\,(0.0) \\
\bottomrule
\end{tabular}
\end{table}

\paragraph{Spike-driven synaptic operations.}
For an input spike train at site $l$, let $N_l$ be the number of input neuron--position pairs and let $s_{l,i,t}\in\{0,1\}$ indicate a spike at phase $t$. Its average firing rate is
\begin{equation}
f_r(l)=\frac{1}{TN_l}\sum_{i=1}^{N_l}\sum_{t=1}^{T}s_{l,i,t}.
\label{eq:energy-firing-rate}
\end{equation}
If each input has the same synaptic fan-out, the accumulate count is
\begin{equation}
\mathrm{SOPs}(l)=f_r(l)\,T\,C_{\mathrm{dense}}(l),
\label{eq:energy-sops}
\end{equation}
where synaptic operations (SOPs) count spike-driven accumulations and $C_{\mathrm{dense}}(l)$ is the equivalent dense MAC count for that operator at the same sequence length. For input-dependent fan-out, including causal attention, we instead count operations per emitted spike:
\begin{equation}
\mathrm{SOPs}(l)=\sum_{i=1}^{N_l}\sum_{t=1}^{T}s_{l,i,t}\,k_{l,i},
\label{eq:energy-fanout}
\end{equation}
where $k_{l,i}$ is the number of active synaptic destinations for input $i$.

\paragraph{Accounting scope.}
Our estimates exclude memory access, data movement, communication, control overhead and the hardware cost of real-valued phase readouts. They do not measure end-to-end energy, power or latency.

\paragraph{Whole-model accounting.}
Let $\mathcal S$ contain the spike-driven operators and $\mathcal D$ the operators executed with dense arithmetic. We compute
\begin{equation}
N_{\mathrm{AC}}=\sum_{l\in\mathcal S}\mathrm{SOPs}(l),\qquad
N_{\mathrm{MAC}}=\sum_{l\in\mathcal D}C_{\mathrm{dense}}(l).
\label{eq:energy-operation-counts}
\end{equation}
Dense arithmetic in the embedding stage and vocabulary projection, together with retained dense operators, contributes to $N_{\mathrm{MAC}}$. Spike-driven attention and feed-forward operators contribute to $N_{\mathrm{AC}}$ according to their executed operations. For the ANN reference, all counted synaptic operations use the dense MAC cost:
\begin{equation}
E_{\mathrm{ANN}}=E_{\mathrm{MAC}}\sum_l C_{\mathrm{dense}}(l).
\label{eq:energy-ann}
\end{equation}
DMPC and DCPN use the same operator partition, pretrained weights, timestep count, tokenizer, inputs, and output-scoring scope within each comparison. Counts are collected separately at 1K, 2K, and 4K for each model and timestep setting, with additional LLaMA-3 8K comparisons at all four timesteps; the reported energy is the mean per evaluated sequence, converted from picojoules to joules. Relative energy changes use $(E_{\mathrm{DCPN}}/E_{\mathrm{DMPC}}-1)\times100\%$. ANN-relative reductions use $(1-E/E_{\mathrm{ANN}})\times100\%$ and are calculated before rounding. The LLaMA-2 $T=8$ DMPC and DCPN energies use the same underlying values as Table~\ref{tab:spike-activity-full}. Table~\ref{tab:energy-all-timesteps} reports the full timestep sweep. At $T=8$ and 4K, DCPN reduces ANN energy by 44.33\% on LLaMA-2 and 43.94\% on LLaMA-3. At LLaMA-3 8K and $T=8$, DMPC and DCPN reduce the theoretical ANN energy estimate by 46.09\% and 45.97\%, respectively. At 8K, DCPN increases energy over the same-$T$ DMPC by 0.73\%, 0.57\%, 0.46\%, and 0.23\% for $T=5,6,7,8$, respectively.

\FloatBarrier

\end{document}